%% file: main.tex
\documentclass[10pt]{article}
\usepackage[a4paper,margin=15mm]{geometry}
\usepackage[T1]{fontenc}
\usepackage[utf8]{inputenc}
\usepackage{lmodern,microtype,graphicx,booktabs,amsmath,amssymb,array,longtable,float,placeins}
\usepackage[numbers,sort&compress]{natbib}
\usepackage[colorlinks=true,allcolors=blue]{hyperref}
\usepackage[font=small,labelfont=bf]{caption}
\usepackage{setspace}
\graphicspath{{figures/}}
\title{MetaBioFab: towards a world model for self-building and self-planning biofoundries}
\author{Yuan Gao$^{1,2}$ \and Tong Si$^{1,2,3,*}$}
\newcommand{\authoraffiliations}{%
\begin{center}\footnotesize
$^1$State Key Laboratory for Quantitative Synthetic Biology, Shenzhen Institute of Synthetic Biology,\\
Shenzhen Institutes of Advanced Technology, Chinese Academy of Sciences, Shenzhen 518055, China\\[2pt]
$^2$University of Chinese Academy of Sciences, Beijing 100049, China\\[2pt]
$^3$Department of Biological Sciences, Faculty of Synthetic Biology,\\
Shenzhen University of Advanced Technology, Shenzhen 518107, China\\[4pt]
\textsuperscript{*}Correspondence: Tong Si (\href{mailto:tong.si@siat.ac.cn}{tong.si@siat.ac.cn}).
\end{center}}
\date{}
\newcommand{\mainfig}[3]{\begin{figure}[!htbp]\centering\includegraphics[width=180mm]{#1}\caption{#2}\label{#3}\end{figure}}
\begin{document}
\maketitle
\authoraffiliations
\input{body.tex}
\begingroup\small
\setlength{\bibsep}{2pt}
\bibliographystyle{naturemag}
\bibliography{references}
\endgroup
\input{supplementary}
\end{document}

%% file: body.tex
\begin{abstract}
Autonomous science calls for AI that can help design the laboratories in which it experiments. Building biofoundries and translating scientific goals into executable workflows draw on scarce expertise spanning biology, automation and systems integration. A laboratory world model could help AI reason from scientific goals to the capabilities a facility would need (self-building), and from a proposed configuration to executable experimental plans (self-planning). We developed MetaBioFab as a step toward this vision. It uses a shared executable model to generate and rehearse experimental plans and evaluate alternative facility configurations. As a first proof of concept, we demonstrate this approach with three assays across five stations, linking experimental requests, registered methods, shared-resource schedules and material states. In a computational comparison of 60 multi-assay designs, the planner returned valid plans for 52 designs with the original configuration and for all 60 with an additional modeled shaker, under the same nominal two-second planning budget and operator capacity. Material-state replay also identified a water-transfer omission shared by 16 plans that passed timing and liquid-conservation checks. Paired recordings of an analysis island and assays run on an Opentrons Flex provide initial physical reference points. These results show how a virtual laboratory can support reasoning about both experimental plans and changes to the facility. Learning from observed runs, failures and expert interventions could extend this foundation toward laboratories whose capabilities evolve with the scientific questions they address.
\end{abstract}
\noindent\textit{We invite groups interested in laboratory world models and benchmarks to collaborate with us (\href{mailto:gaoyuanbio@qq.com}{gaoyuanbio@qq.com} or \href{mailto:tong.si@siat.ac.cn}{tong.si@siat.ac.cn}).}
\medskip

Scientists designing a new experiment sometimes have to design part of the laboratory itself. A question may require a new measurement, a different combination of instruments, or a way to move samples between procedures that have never been connected. The scientific goal determines the capabilities required; the available capabilities determine which experiments can be attempted. For autonomous science, this reciprocal relationship makes the laboratory itself an object of reasoning and design. We envision AI systems that help develop experimental capabilities while learning how to use them, so that questions, methods and the means of testing those questions can evolve together.

Biofoundries provide a concrete setting for this vision. By integrating standardized biological methods, automation and analytics, they extend the scale and complexity of synthetic biology experiments\cite{hillson2019,holowko2021,chao2017,si2017,hamedirad2019,carbonell2018}. Establishing or reconfiguring a facility requires decisions about instruments, physical interfaces, sample transport and control software, drawing on specialist teams and commercial integration providers\cite{holowko2021}.
Within an operational facility, adapting to a new scientific objective still requires choices about methods, material flows and the capabilities needed to carry them out. Practitioners have identified expertise spanning wet biology and automation as particularly scarce\cite{holowko2021}.
Access to equipment alone therefore leaves a further challenge: making the knowledge required to assemble and use experimental capabilities explicit, reusable and adaptable.

We frame this challenge as two coupled design problems (Supplementary Fig.~\ref{fig:vision}). In self-building, an agent would infer the capabilities needed for a scientific objective and propose how to assemble or reconfigure the corresponding instruments, methods and interfaces. In self-planning, it would compose and rehearse experiments within a given configuration, allocating resources and anticipating changes in samples and materials. A plan that cannot be executed may reveal a missing capability; a change in capability may make a new class of plans possible. Evaluating either decision requires a model of how actions interact with the experimental environment. A laboratory world model would allow an agent to ask both what a facility can do and what the facility would need to become.

World models enable agents to learn representations of environmental dynamics and evaluate behavior within them\cite{ha2018worldmodels}. In a laboratory, such a representation should connect experimental goals to instruments, operators, materials and the consequences of proposed actions. It should support counterfactual questions: would an added instrument remove a bottleneck, could a different handoff make a workflow executable, and which assumptions about a protocol need to be checked experimentally? Observed runs, failures and expert corrections could progressively refine the model and its conditions of applicability. Such a model would preserve the knowledge gained while establishing an experimental capability, enabling subsequent researchers and agents to reuse, test and extend it. The long-term objective is to make the capacity to obtain reliable evidence itself cumulative.

Several lines of work underpin this approach. Protocol languages and hardware abstractions make procedures and device capabilities explicit\cite{biocoder2010,parpar2012,wetlabaccelerator2017,pylabrobot2023}; automated planning and workflow verification connect these descriptions to executable operations\cite{roboliq,labcompiler}. LabscriptAI addresses the programming barrier through an execution-aware agent harness\cite{labscriptai}, while PRISM uses simulation feedback to refine robotic protocols\cite{prism}. LabBuilder extends reasoning to the physical arrangement of laboratory assets\cite{labbuilder}, and VERID combines persistent liquid and spatial state with simulated and physical execution\cite{verid}. Scheduling methods address concurrent demands on devices and operators\cite{brucker1999,kolisch1996,laborie2018,nist}, while economic models provide criteria for comparing plans and resource use\cite{woo2024,heo2026}. Together, these developments raise a question: how can a representation support reasoning over both the experiments to be performed and the facility configuration that makes them possible?

We start with the operational relationship between a configured biofoundry and the multi-assay plans it can support. MetaBioFab represents registered methods, instrument capabilities, shared resources and material states in one executable model (Fig.~\ref{fig:concept}). It connects natural-language intent interpretation to method compilation, scheduling and virtual rehearsal for cell-free GFP expression, BCA protein quantification and PicoGreen DNA quantification across five stations and one shared operator. Following a capability-benchmark framing\cite{hillson2023benchmark}, we treat this system as an executable digital model, distinct from a bidirectionally connected digital twin\cite{kritzinger2018}, and summarize each component's acceptance conditions and results in Table~\ref{tab:benchmark}. We also compare modeled time and operating cost using the Experiment Price Index (EPI)\cite{woo2024,heo2026}. The language model interprets the request; the method compiler defines the tasks; the scheduler chooses equipment and times; deterministic checkers assess the resulting commitments. We evaluate intent interpretation and downstream planning separately. Counterfactual resource comparisons test how added capacity changes plan availability; timing, quantity and location checks test complementary conditions for carrying out the proposed actions. Paired laboratory recordings and model views, together with Flex demonstrations, provide initial physical reference points (Fig.~\ref{fig:physical-demo}). This operational starting point makes the relationship between experimental plans and laboratory configuration explicit and testable, laying a foundation for models that learn how experimental capabilities should be used and expanded.

\mainfig{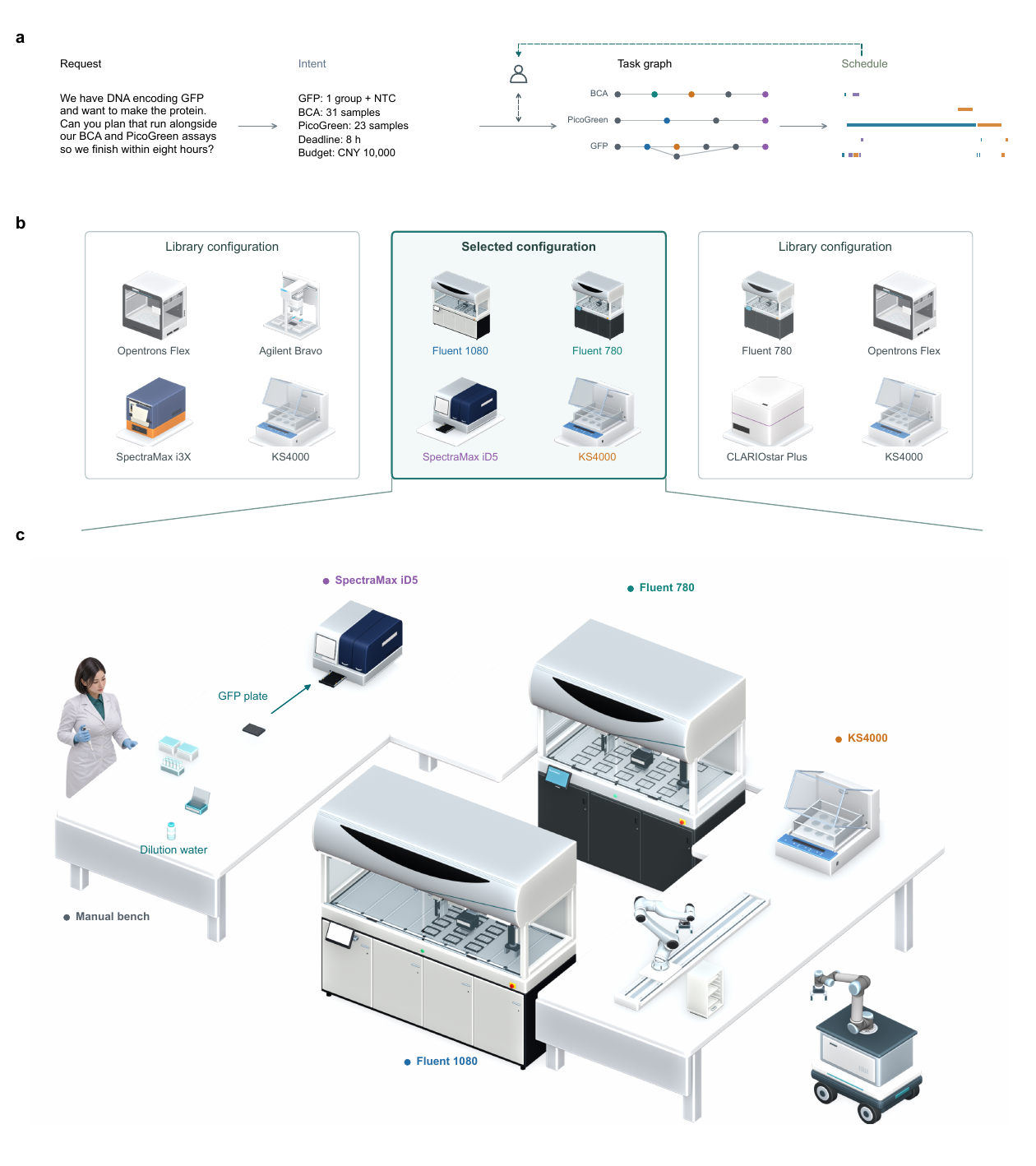}{\textbf{One executable representation connects planning to rehearsal.} \textbf{a,} An illustrative request for GFP expression, BCA and PicoGreen is mapped to a typed intent, a task graph and a resource schedule. Task-node colors identify the assigned stations in c. Dashed arrows show proposed feedback to the requester during deployment. The language benchmark evaluates the intent before confirmation. \textbf{b,} The center card shows the four instruments configured for this workload. The outer cards illustrate other combinations of library assets. Lines from the center card expand the selected configuration in c. \textbf{c,} At 11,817\,s, the GFP plate is in transit from the manual bench to the SpectraMax iD5, and dilution water remains at the bench. The operator is an illustrative composite. The mobile arm, rail-mounted arm and bench plate rack illustrate an optional handoff configuration. All benchmark transfers use the shared operator. Asset-access contracts are tested on separate action traces.}{fig:concept}

\section*{Results}
\subsection*{Location replay identifies an omitted movement and tests its repair}

Material-location replay exposed one compiler defect in all 16 GFP-containing discovery plans. The other eight discovery plans did not contain GFP and had no location failures. For example, in \texttt{test-00} the diagnostic identified \texttt{J1:WATER} at \texttt{staging:device:19:J1:WATER} just before the \texttt{J1:prepare\_plate} liquid event, which required the stock at the bench. The original carrier assignment carried the reaction tubes to plate preparation and omitted the separate water stock. Timing and component conservation both passed. In the revised compiler, the \texttt{stage\_dilution\_water} task and its dependency carriers route the stock from assembly to the bench. Plate preparation depends on this staging step. The location audit automatically reported the stock and station mismatch. Inspection of the carrier declarations traced it to the omitted branch. All 24 separately frozen repair workloads passed independent timing, conservation and location checks. A retrospective rerun of the 16 original GFP workloads with the revised compiler also passed all three checks. In the water-carrier omission test, removing the stock ID from post-assembly carrier lists left the stock's liquid actions intact. The location checker flagged all 24 variants at liquid use, while timing and quantity checks passed (Fig.~\ref{fig:layers}b,c and Supplementary Table~\ref{tab:event-trace}).

\mainfig{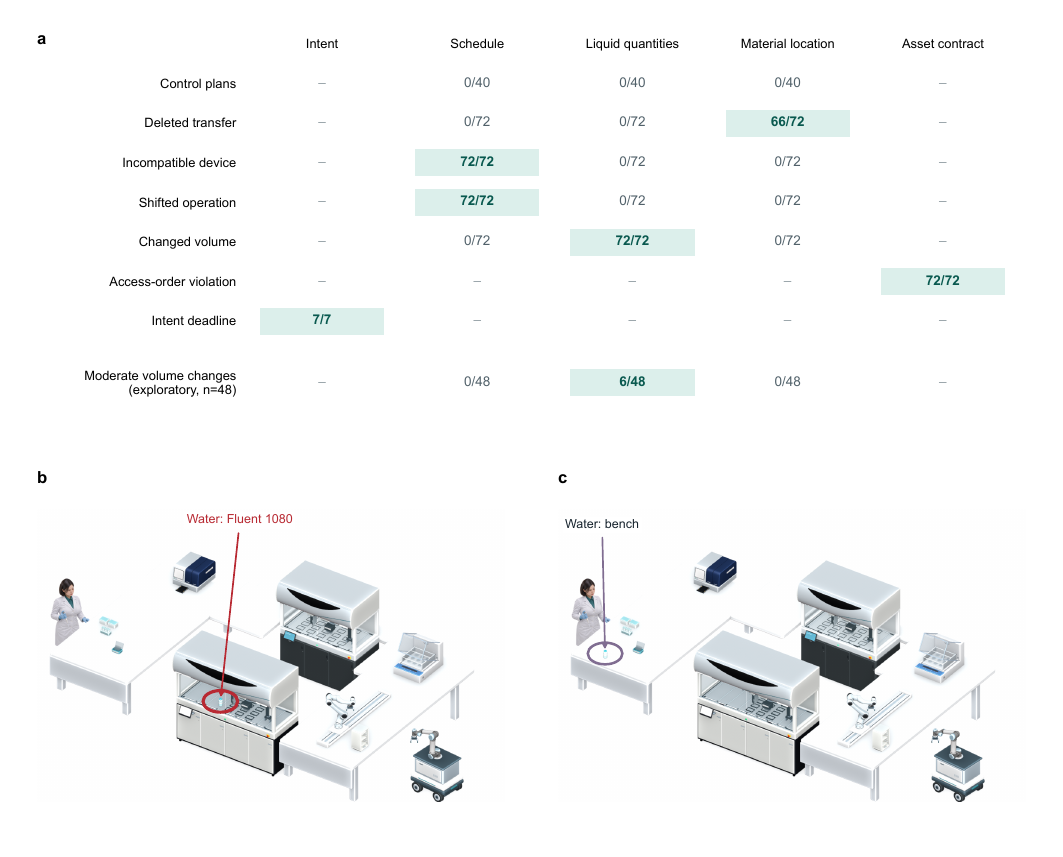}{\textbf{Complementary checks and the dilution-water repair.} \textbf{a,} Detections by error type and checking layer, with counts computed from the retained mutations. Entries give detections per tested case. A dash marks a check outside the input's scope. Liquid quantities include conservation and transfer bounds; the 72 extreme volume edits triggered the bounds. The moderate-dose row reports a separate exploratory challenge. The intent column measures agreement with benchmark reference intents. Autonomous verification of new requests remains untested. Asset-access probes are separate action traces. \textbf{b,c,} Identical camera views localize the dilution-water stock before and after explicit bench staging. Red marks the erroneous location; the corrected stock uses the material-location layer color. The 24 repaired plans pass timing, conservation and location checks.}{fig:layers}

Across the frozen mutation suite, schedule checks flagged 144 row variants, quantity checks flagged 72 extreme transfer requests, and location replay flagged 66 missing cross-station movements. The observed detections were disjoint within this suite. Each mutation family targeted one field or event type, so the results show that each layer can detect a defect the others miss. The suite does not estimate how often naturally occurring errors fall into each class. The extreme-volume detections came from transfer bounds, including nonnegative volume, source stock and destination capacity. Separate access and intent probes detected 72 invalid action orders and seven recorded deadline errors, bringing the total to 361 construction-confirmed violations. The 40 unchanged and six station-equivalent records were unflagged. In the separate 26-asset lifecycle study, all positive traces were accepted and all 156 specified invalid-order probes were rejected. In a separate challenge, 48 event edits changed doses while leaving the compiled recipe fixed. The quantity checker rejected six edits on stock or capacity bounds. The other 42 passed the tested timing, quantity and location checks. In a separate retrospective check, the existing digital action guard rejected all 48 event edits with \texttt{ACTION\_TAMPERED} by regenerating events from the plan. That guard tests consistency with the compiled plan. Assay recipe conformity requires an independent reference for the graph itself. Such a check would compare per-well components, volumes or dilution ratios, and standard and control roles against a separately frozen method specification\cite{aegis}.

\subsection*{A shared plan aligns equipment use, plate roles and material state}

The compiler translates three registered assays into task graphs containing controls, standards, liquid actions and named material movements. A representative workload combines GFP expression with 31 BCA and 23 PicoGreen unknowns (Fig.~\ref{fig:rehearsal}). Independent preparation and reading overlap the long GFP incubation, while one operator handles manual preparation, transfers and instrument loading. The BCA plate contains 31 unknowns and nine standards (including the zero-concentration standard), all in duplicate (80 wells). The PicoGreen and GFP read plates occupy 54 and 2 wells, respectively. Both manual transfers and human preparation of opaque cellfreeMIX and standards are represented explicitly.

Four recorded task milestones connect the schedule to the scene and ledger. The plate maps distinguish sample, standard, blank, positive-template and no-template roles rather than using visual similarity as evidence of state agreement. An independent Python--JavaScript comparison found no differences in identity, location, action or component-volume fields across 2,334 sampled states from 24 plans.

\mainfig{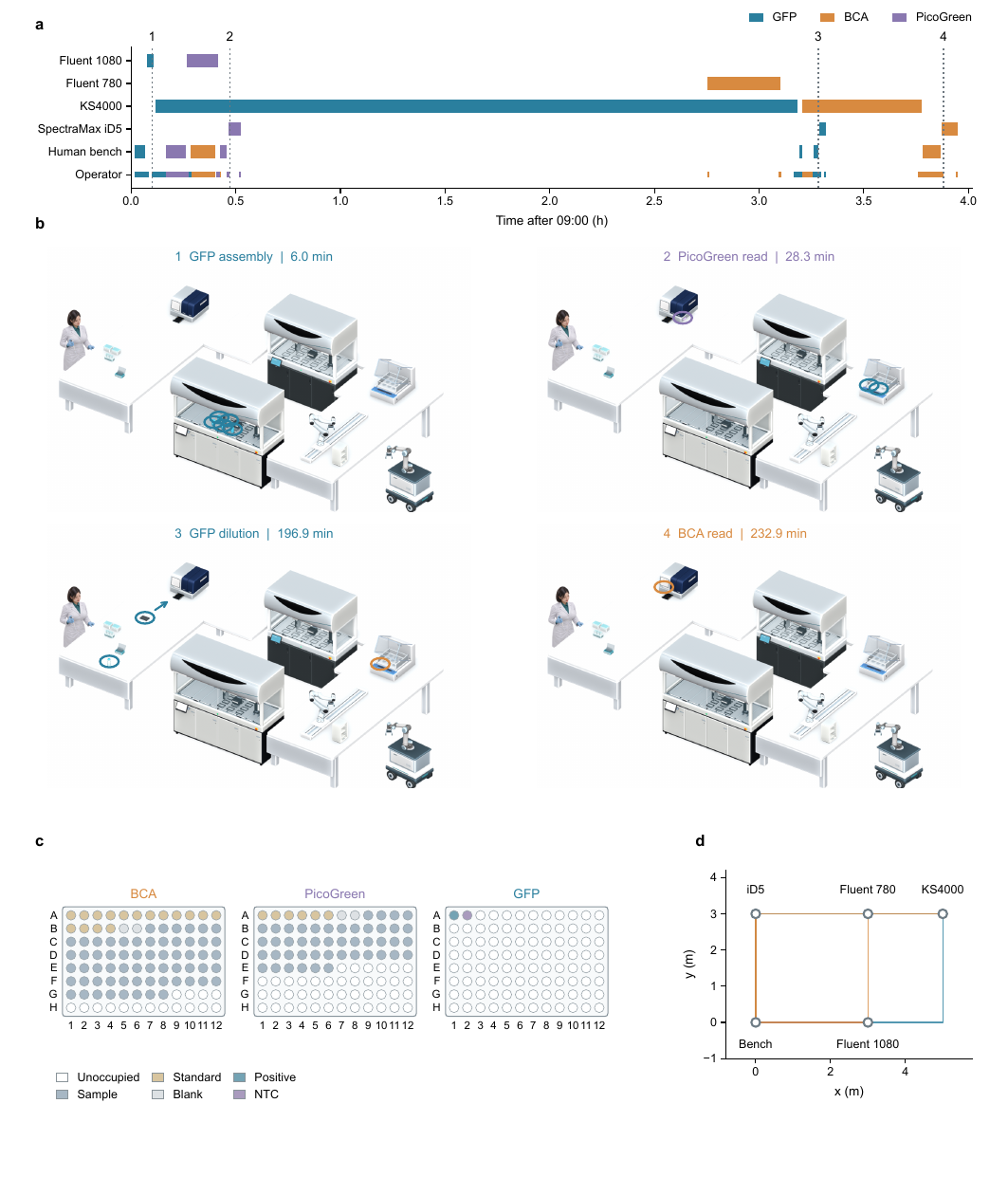}{\textbf{One workload viewed through time, state and movement.} \textbf{a,} Device operations and shared-operator reservations, with four numbered task times. The axis extends beyond the last BCA read. \textbf{b,} Complete scene views at the corresponding times; colored circles identify recorded active carriers, and the arrow marks the represented transfer. Carrier glyphs are enlarged for readability. \textbf{c,} Roles assigned to occupied wells by the compiler, with a common role legend. Final occupied-well volumes are 225, 200 and 100\,$\mu$L for BCA, PicoGreen and GFP. Exact component volumes accompany the source data. \textbf{d,} Interstation movements in the configured layout, using the same Manhattan routes as the transport model.}{fig:rehearsal}

\input{benchmark-table.tex}

\subsection*{Language models interpret requests beyond the controlled grammar}

DeepSeek Flash and Pro recovered exact reference intents for 66/72 and 71/72 supported requests, compared with 24/72 for the rule parser (Supplementary Fig.~\ref{fig:language}). The 72 requests express 24 semantic designs in controlled English, open English and mixed Chinese--English. Flash matched 24, 22 and 20 requests in these styles; Pro matched 24, 24 and 23. The supported-request bootstrap intervals, obtained by clustering paraphrases by semantic design, were 84.7--97.2\% and 95.8--100\%. Both models rejected all 12 unsupported requests. Their strict clarification scores were 8/12 and 11/12; scorer-alias diagnostics and all failed outputs are retained in the supplementary analysis.

All seven supported-request errors changed the completion deadline despite an explicit time origin. A schedule can satisfy an incorrectly interpreted deadline. The benchmark detects this mismatch by comparing the typed intent with a reference written before the model ran. Before accepting a schedule, the requester or operator should review the original request alongside the typed intent to confirm the resolved clock deadline, time origin and binding limits. The benchmark scores precede this confirmation step. Median end-to-end latency was 2.79\,s for Flash and 9.07\,s for Pro, with aggregate tariff estimates below US\$0.09 and US\$0.59 per 120 calls, respectively.

\subsection*{Constraint search increases valid-plan returns under shared-resource limits}

Sixty workload designs span 1, 3, 6, 9 or 12 experiments, two handling policies and two completion horizons. The initial comparison crossed 60 designs, two objectives, three planners and three executions per design, yielding 1,080 outcomes. All 693 returned plans passed the applicable timing, conservation and location checks. Under the fastest objective, CP-SAT returned 156/180 valid plans, parallel greedy 96/180 and serial FIFO 90/180. Longer searches classified 53 designs as feasible and seven as infeasible (three standard-policy and four tight-policy designs) within the concurrent model (Fig.~\ref{fig:scheduling}b). Supplementary Table~\ref{tab:solver-status} separates certified infeasibility, unresolved solver returns and heuristic nonreturns, with additional return rates on the 53 certified-feasible designs. FIFO adds whole-experiment precedence, so its infeasibility certificates apply to a more restrictive model.

On the fixed 20-design subset, CP-SAT returned valid plans for all 18 feasible designs and proved two infeasible under each nominal budget (2, 10 and 60\,s). Serial and parallel SGS returned valid plans for 12/18 and 4/18 of the feasible designs at each budget, respectively (Fig.~\ref{fig:scheduling}a and Supplementary Table~\ref{tab:subset-status}). At 2\,s, one serial-SGS call exhausted its allowance. The other SGS nonreturns terminated without a plan under the fixed single-pass policy. At the nominal 2-s setting, 45/360 initial CP-SAT calls and 4/20 subset calls took more than 2.001\,s including plan assembly and internal checks; the maxima were 3.691 and 2.083\,s, respectively. Median planning times were 0.033\,s for serial SGS and 0.022\,s for parallel SGS (Supplementary Table~\ref{tab:planner-wall-times}). The SGS variants adapt classical scheduling schemes to explicit transfers, alternative devices and maximum waiting windows\cite{kolisch1996,kolisch2006}. Longer allowances did not improve their return counts under the fixed search policies. Across 32 jointly valid fastest-objective workloads in the initial comparison, CP-SAT reduced makespan relative to parallel greedy by 4.59\% on average (95\% workload-bootstrap interval 2.55--6.75\%). This gain applies to the implemented comparators; manual planning and matched vendor-simulator workflows have not yet been measured.

\subsection*{Modeled economics distinguish concurrency from operating-cost savings}
\input{economics-results.tex}

\subsection*{Shaker outage outcomes depend on the configured handling window}

The fault studies used different workload sets and injection phases. The reader was unavailable from 1 to 3,600\,s in 24 repair workloads. All 24 replans returned valid schedules with no makespan increase. Across the 24 workloads, 32 reader operations overlapped the outage in the baseline and were shifted later by 50--2,516\,s on the same device. In 18 independently valid baseline workloads, a 240-s KS4000 outage began 60\,s before the first unstarted incubation on that shaker. All nine standard-policy workloads returned valid revised schedules with a 180-s makespan increase (Fig.~\ref{fig:scheduling}e). All nine tight-policy workloads were proved INFEASIBLE (Supplementary Table~\ref{tab:outage-proofs}). In all 18 cases, frozen assembly and the earliest post-outage incubation start imply a lower bound of 417 s from the end of the assembly process to the start of the incubation process. This exceeds the tight 360-s window and fits within the standard 600-s window. Both limits are engineering assumptions. Returned plans avoided the outage and preserved operations that had already started. The results characterize the two specified scenarios. A matched device-sensitivity comparison would require the same workloads, outage durations and injection phases.

\mainfig{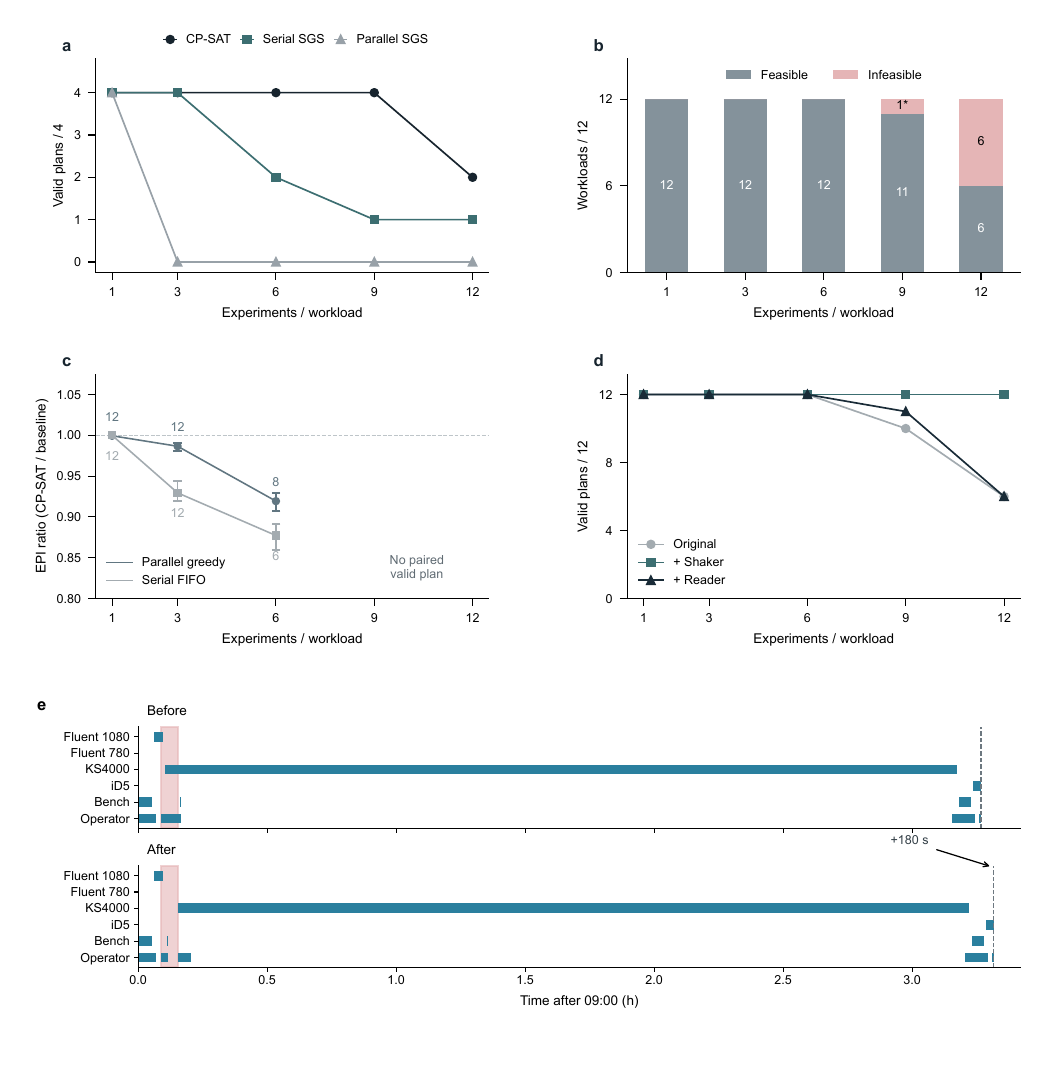}{\textbf{Scheduling, modeled economics and bottleneck sensitivity.} \textbf{a,} Valid-plan returns on the common 20-workload subset under the nominal 2-s budget; each load contains four designs. \textbf{b,} Final feasibility classifications for all 60 designs. The marked load-nine case required a subsequent 93.6-s infeasibility proof. \textbf{c,} Paired modeled EPI ratios relative to parallel greedy and FIFO, averaged within each workload before summarizing by load. Whiskers show the within-load minimum and maximum; numbers give jointly valid workload counts. Missing points indicate no jointly valid workload. \textbf{d,} Independent sensitivity runs with the original resources or one additional hypothetical shaker or reader, with the same configured 2-s budget. \textbf{e,} Resource-aligned schedules before and after a representative shaker outage. Shading marks the unavailable interval; the arrow indicates the 180-s completion shift. The representative saved schedule pair is an independently checked reconstruction, not an additional outcome in the fault count.}{fig:scheduling}

\subsection*{Facility bindings turn equipment assets into a defined planning domain}

MetaBioFab connects facility instances to reusable geometry and explicit task eligibility. The Shenzhen Synthetic Biology Infrastructure catalog supplies 73 instrument instances and 52 distinct model designations. Fifty-four instances bind to 43 asset identifiers, leaving 19 instances unassigned; the full library contains 71 assets (Supplementary Fig.~\ref{fig:assets}). Sixty-four assets declare joints, 65 contain animation poses and 26 provide access lifecycles. These overlapping features support reusable scenes and mechanism checks rather than implying that every asset can execute a registered assay.

\begin{figure}[H]\centering
\includegraphics[width=180mm]{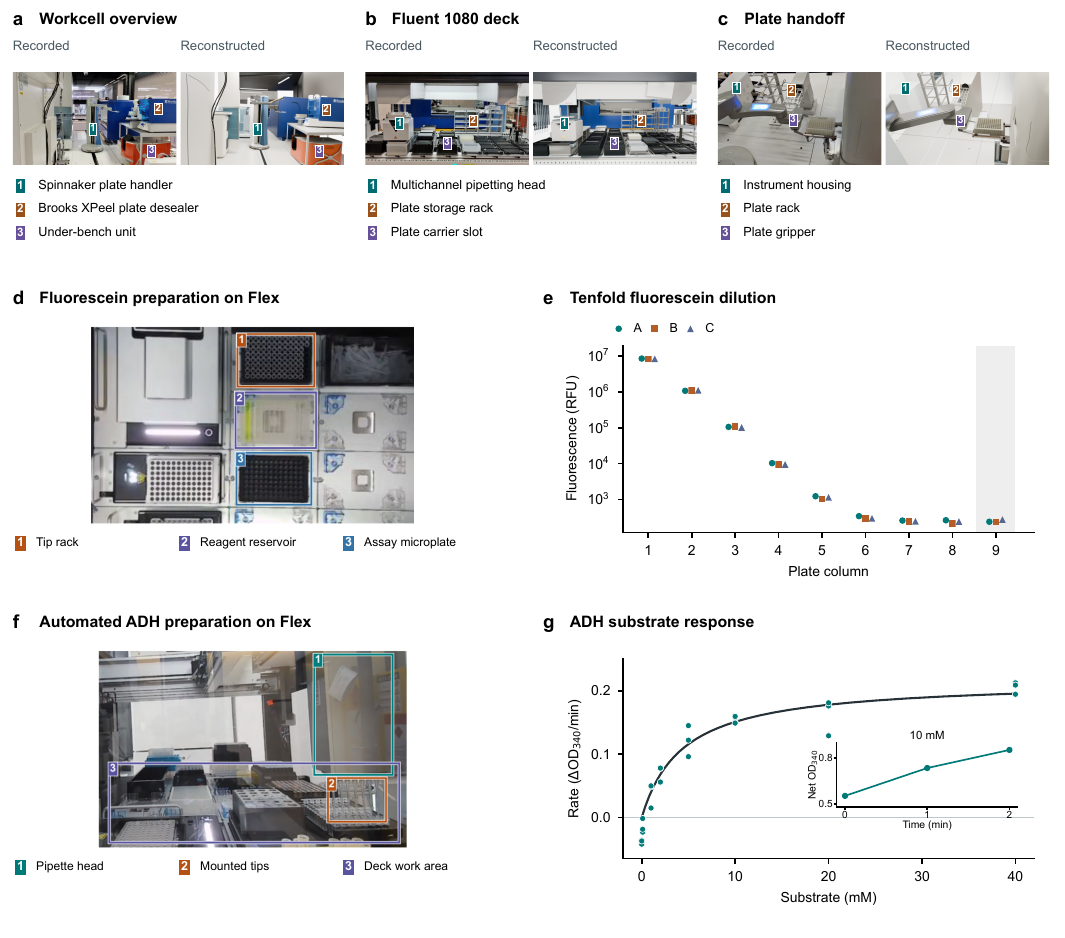}
\caption{\textbf{Initial physical demonstrations.} \textbf{a--c,} Recorded (left) and reconstructed (right) views of the analysis island. Matching numbers identify components in the workcell overview, Fluent~1080 deck and plate handoff at 46.0, 40.4 and 12.0\,s in the aligned recording, respectively. \textbf{d,} Opentrons Flex deck during the fluorescein run. \textbf{e,} Fluorescence in rows A, B and C of one plate across a tenfold dilution series (columns 1--8). Column 9 contains blanks. \textbf{f,} Video frame showing the pipette head and mounted tips during automated ADH preparation. \textbf{g,} ADH rates for three technical replicates at each substrate concentration, calculated over 0--2\,min after subtraction of the matched no-enzyme blank. An unweighted Michaelis--Menten fit to the mean rates at seven nonzero concentrations gave apparent $K_m=4.36$\,mM and $V_{\max}=0.217$ $\Delta\mathrm{OD}_{340}$/min. Inset, blank-corrected absorbance for one replicate at 10\,mM (rate, 0.151 $\Delta\mathrm{OD}_{340}$/min).}\label{fig:physical-demo}
\end{figure}

The asset models correspond to working instruments. Recorded and reconstructed views of the analysis island show the same workcell arrangement, pipetting head and plate-storage positions on the Fluent~1080, and rack and gripper at the plate handoff (Fig.~\ref{fig:physical-demo}a--c). On an Opentrons Flex, we ran a tenfold fluorescein dilution series and an automated alcohol dehydrogenase (ADH) assay. Fluorescence decreased across the dilution series toward the blank level (Fig.~\ref{fig:physical-demo}d,e). The ADH substrate response gave an apparent $K_m$ of 4.36\,mM (Fig.~\ref{fig:physical-demo}f,g).

The main benchmark uses five stations: Fluent~1080, Fluent~780, SpectraMax iD5, a demonstration KS4000 and a human bench. Their capability records specify eligible labware, optics, conditions and capacity. This configuration connects the resource to a precise use case, while the wider library supplies assets for other contract and visualization tasks. Five additional digital layouts illustrate rail-mounted, central-arm, vertically stacked, compact and rotary-platform configurations (Supplementary Fig.~\ref{fig:rizon}).

Device choice is part of the plan rather than a fixed instrument sequence. Eighteen illustrative interventions crossed the three registered assays, availability of both Fluent models or either model alone, and fastest or cheapest objectives. All 18 returned plans passed arithmetic, component-conservation and material-location checks. With both instruments available, the fastest objective selected Fluent~1080 and the cheapest selected Fluent~780 for all three assays; restricting availability produced a valid plan on the remaining instrument. These examples isolate selection among registered profiles (Supplementary Table~\ref{tab:hardware-examples}).

\FloatBarrier

\section*{Discussion}

MetaBioFab demonstrates a pre-execution capability: locating errors that become visible only when a plan's timing, quantities, material locations and equipment states are represented explicitly. The dilution-water example connects discovery to repair and independent rechecking. Its practical contribution is a traceable account of which stock is required, where and when, alongside the shared-resource schedule. Three-dimensional assets place these commitments in an inspectable scene; the present experiments establish the symbolic checks rather than a measured improvement in human inspection.

The contribution is a facility-linked representation and a component-resolved benchmark across three registered biological methods. LabBuilder evaluates generated layouts, PRISM tests protocol refinement and execution, and VERID maintains workcell state through simulation and hardware dispatch\cite{labbuilder,prism,verid}. Here, a shared representation lets us compare what scheduling, conservation and location checks establish on plans that compete for the same configured resources. A missing handoff can pass timing and conservation, and a dose edit within stock and capacity limits can pass all three benchmark checks. The separate action guard catches event edits that disagree with the graph. Method conformity requires an independent specification for that graph. Supplementary Table~\ref{tab:related-work} compares reported capabilities and distinguishes physical coordination from shared-resource scheduling. It provides context for these differences in evaluation scope.

A capability benchmark should inform a development decision rather than equate an instrument count with readiness\cite{hillson2023benchmark}. This evidence supports maintaining the registered compiler and independent checking tests as computational components while further developing intent clarification, recipe checking and resource-aware recovery. It does not support hardware release or procurement on the basis of nominal EPI alone. Small makespan gains and tied cheapest-objective costs show that the strongest benefit here is valid-plan coverage and explicit failure diagnosis. Economic benefit depends on how often a detected error would require recovery or repetition in practice.

A minimal physical comparison would pair the planned and observed events of one cross-station workflow, including handoff location and timing and a measured liquid-delivery or readout quantity. Matched manual planning and vendor analysis could assess practical alternatives on shared inputs. A separate comparison of two-dimensional records and three-dimensional replay with the same state information could assess inspection accuracy and time. These comparisons require new observations.

These results come from one configured facility, a single shared operator and three registered methods. A direct test of the expertise that multi-assay planning demands would compare the system with experienced planners working on the same requests and record planning time and errors. We have not performed this comparison.

The representation also points toward a laboratory world model. The capacity comparison is a minimal instance of self-building: within the model, an added shaker rather than an added reader made all 60 designs executable. Planning and rehearsal within a fixed configuration correspond to self-planning. The model predicts how a plan changes equipment occupancy, liquid volumes and stock locations over time. Before execution, these predicted states can be checked against the scheduling and material constraints. In this study, the recorded plans and event traces allowed us to trace a failed check to a particular transfer. Initial recordings on the analysis island and an Opentrons Flex (Fig.~\ref{fig:physical-demo}) show how the model corresponds to working instruments. Recording predicted and observed events from the same run would provide a first calibration against the physical facility\cite{kritzinger2018}. Shared facility configurations and records of executed runs would allow other biofoundries to compare these models and benchmarks across sites.

\section*{Methods}
\subsection*{Representation and execution-aware harness}

The language interface uses the existing LabscriptAI authoring loop with one model and sequential tool execution\cite{labscriptai}, following the broader separation of reasoning, tool actions and embodied program generation\cite{react2023,codepolicies2023}. Its two relevant tools compile a typed experiment intent or request clarification. The intent states simulation-assumption acceptance, methods, unknown-sample counts, replicates, enabled device identities, releases, deadlines and a nominal operating budget. The local workday starts at 09:00 Asia/Shanghai, defined as $t=0$; thus 16:00 maps to a 25,200\,s deadline and 10:00 to a 3,600\,s release. Missing required values trigger a structured question, whereas an explicit unsupported setting is preserved for compiler rejection. At most three compiler attempts are allowed; successful compilation or clarification ends the loop.

The deterministic compiler instantiates the method registry into a directed task graph. It adds sample and control identities, a plate map, initial stocks, liquid-transfer actions, resource candidates and temporal constraints. Version~3 task and dependency records explicitly identify their carriers, including the separate dilution-water branch. A schedule specifies operation and transfer intervals, equipment choices and reservations. The material engine consumes time-ordered start, finish and liquid-completion events, retaining parent--well relationships, component volumes and root-container locations. The same plan supplies the shared-scene replay state and schedule-linked snapshots; the separately identified instrument-detail examples use their own recorded protocol states. A secondary browser-state check samples every event boundary and interval midpoint across the 24 repair plans. It compares JavaScript and Python identity, event count, action phase, root/well location and component-volume fields. Arithmetic validation runs on the underlying records; image pixels are not an input to the checker.

\subsection*{Facility sources and digital assets}

The facility inventory was assembled from the published SIAT instrumentation catalog (\url{https://infrasynbio.siat.ac.cn/platform/instrumentation}). Instance-to-asset bindings are explicit records, and distinct model counts are based on the raw model strings rather than a new model taxonomy. Unknown matches remain unassigned. Geometry and contracts remain in the original asset resource; the accompanying package stores references, hashes, licensing metadata, small contract outputs and figure sources. The scheduling and ledger analyses used asset identifiers and declared capabilities.

A fresh per-asset contract execution exercises the declared joints, poses and access lifecycle where present, and geometry/static checks otherwise. Joint, pose, lifecycle and liquid-profile counts are independent feature counts. They do not automatically confer a registered assay capability. The selectable assay catalog instead specifies device eligibility, optics, labware, capacities and allowed conditions for Fluent~1080 (instance~19), Fluent~780 (instance~18), iD5 (instance~67), a demonstration KS4000 and the human bench. The rail island has its own station set and contracts. Existing Opentrons official analysis files and MuJoCo traces are preserved as separately identified digital protocol examples\cite{mujoco2012}. Third-party asset sources are recorded individually, including ChemLab-Assets geometry\cite{chemlabassets2026}. Reused components and derivative assemblies carry CC BY-NC 4.0 and upstream third-party exceptions; per-asset credits retain these terms separately from the original software license.

Whole-instrument views and shared-scene panels use native source geometry rendered in Blender~5.2.0 LTS with Workbench, Standard colour management, cavity shading and orthographic cameras. The shared rehearsal scene has a continuous 0.90-m-high U-shaped counter, floor-standing Fluent cabinets and countertop reader, shaker and manual preparation assets. Its five station anchors exactly match the compact scheduling coordinates: bench $(0,0)$, Fluent~1080 $(3,0)$, Fluent~780 $(3,3)$, iD5 $(0,3)$ and KS4000 $(5,3)$ m. This assembly is a configured layout linked to facility identities; it is not a surveyed floorplan. Scene frames are exported at 2,400$\times$1,500 pixels with a transparent background and composited onto white. Carrier glyphs are enlarged visual markers; the instrument geometry retains its source scale. The circular detail insets use the native MuJoCo renderer. Fluent mechanism motion and tube levels come from the existing dry mechanism preview and recorded GFP ledger, respectively. Flex tip and plate liquids derive from the commands in the official serial-dilution protocol analysis. These local views illustrate mechanism and accounting detail independently of the shared three-assay schedule. A local viewer exposes command-linked joint values and liquid volumes alongside the native frames; its control-page captures are supplied as supplementary source material. Scene annotations, panel letters and quantitative graphics are vector overlays assembled in Python. The source data record source hashes, camera/projection metadata, scene inputs and the state times used for each image. The original Rizon4 island demonstration remains a separate resource example.

\subsection*{Registered methods and liquid assumptions}

GFP uses the registered CFXpress demonstration: one positive-template group and a no-template group, one to four replicates per group, 50\,$\mu$L tube reactions, 30\,$^{\circ}$C incubation for 10,800\,s, stopping on ice and Ex488/Em525 fluorescence\cite{gfpmanual}. The 45\,$\mu$L opaque MIX plus 5\,$\mu$L DNA or water, assumed DNA stock concentration and fivefold read dilution (20\,$\mu$L reaction plus 80\,$\mu$L water) are explicitly accepted demonstration choices. Human-prepared MIX is not reconstructed by the model.

BCA uses 25\,$\mu$L sample plus 200\,$\mu$L working reagent, a 50:1 A:B working-reagent ratio, 30\,s mixing, 37\,$^{\circ}$C incubation for 1,800\,s and 562\,nm absorbance\cite{bcamanual}. Its nine standard concentrations are 2,000, 1,500, 1,000, 750, 500, 250, 125, 25 and 0\,$\mu$g\,mL$^{-1}$. PicoGreen uses 100\,$\mu$L pre-diluted sample plus 100\,$\mu$L working reagent, four registered standard levels of 1,000, 100, 10 and 0\,ng\,mL$^{-1}$, a 120--300\,s dark-incubation window and Ex480/Em520 fluorescence\cite{picomanual}. Standards and working reagents are human-prepared. 

Processing durations, setup, cleanup, dead volumes, initial stocks and nominal rates are explicit catalog or method parameters. Each batch uses at most 96 wells. The load study stages 4,608 tips, 12 black and 12 clear plates, 96 tubes and 24 reservoirs for every method; these are benchmark assumptions, not measured inventory. The compiler sets a standard assembly-to-incubation limit of 600\,s as an engineering assumption for GFP and BCA. The tight policy uses 360\,s and reduces the GFP cold-stop and BCA equilibration limits to 110 and 120\,s. Both policies use the manufacturer-derived PicoGreen window. Supplementary Table~\ref{tab:evidence-versions} identifies the compiler revision used for these settings.

\subsection*{Constraint model and baselines}

Each task $i$ chooses an eligible resource $r$ with integer start and end times $s_i,e_i$ and resource-dependent duration $d_{ir}$. Each device serves one assay task at a time, so its intervals do not overlap. Catalog capacity is a single-batch eligibility limit; cross-assay co-incubation and batching are not modeled. A single operator is reserved for complete manual operations and transfers, and instrument loading and cleanup. Every dependency includes a transfer interval; cross-station duration is the ceiling of Manhattan distance divided by 0.8\,m\,s$^{-1}$, plus a 20\,s handoff, while a same-station handoff takes 5\,s. The coordinates belong to three configured layouts. Sample waiting windows refer to the relevant process boundaries, including loading offsets. Releases, deadlines, availability and external reservations constrain all applicable intervals.

Nominal consumable, device and operator costs are accumulated in integer cents and bounded by the supplied budget. Hourly resource rates are CNY~180 and 100 for the two liquid handlers, 90 for the reader, 25 for the shaker and 60 for the operator. The fastest objective minimizes makespan; the cheapest minimizes nominal operating cost. Costs are model parameters rather than measured spending. A solver's OPTIMAL status applies only to the finite configured model, layout and objective.

OR-Tools CP-SAT~9.15.6755\cite{ortools2026} uses one worker and seed~7. The initial comparison sets a nominal two-second planning budget for CP-SAT, parallel greedy and FIFO. CP-SAT and FIFO deduct model construction from the configured solver allowance. Parallel greedy checks elapsed time at search checkpoints while testing deterministic dispatch candidates and repairing a bounded number of maximum-wait conflicts. FIFO adds whole-experiment precedence to the same CP model, restricting the feasible set. The external planning timer includes returned-plan assembly and internal validation. Independent scoring is timed separately. Supplementary Table~\ref{tab:planner-wall-times} reports observed planning-call times.

The retrospective baseline extension implements serial and parallel SGS\cite{kolisch1996,kolisch2006}, adapted to device alternatives, explicit transfers and maximum waiting windows. The serial scheme inserts a prioritized ready task at its earliest legal position. The parallel scheme enumerates legal task--device placements, advances to the earliest feasible event, then chooses among placements eligible at that event. Both forward-check immediate maximum-wait children. Four fixed priorities are compared separately for each scheme on six development designs; the policy is selected by valid-plan rate, followed by makespan and fixed rule order. Input order is selected for both. Each of the same 20 test designs is then run independently at 2, 10 and 60\,s. The schemes do not restart or expand their search after a terminal failure. One 2-s serial-SGS execution exhausted its cap and is retained as unresolved rather than infeasible. Complete configuration digests, source amendments and superseded results are retained.

\subsection*{Study design and independent scoring}

The legacy taskgraph-v2 replay exposed the water-stock defect before the corrected compiler was frozen. The revised taskgraph-v3 compiler was then used for the 60-design benchmark and the 24-workload repair set. The change added the water-staging dependency and generalized explicit carrier declarations to all methods. The same revision added a tight handling policy and updated the PicoGreen standard series from five levels to four. The legacy and revised evaluations therefore use distinct compiler configurations (Supplementary Table~\ref{tab:evidence-versions}). The revised benchmark froze specifications, scorers and source dependencies after six development workloads and separate language probes. All 693 returned plans and the 18 device-choice examples use \texttt{biofoundry.taskgraph.v3} and the frozen compiler identified in Supplementary Table~\ref{tab:evidence-versions}. Schedulers receive reference typed intents, isolating their outcomes from language-interpretation errors. The 60 scheduling designs cross five loads, two handling policies, two horizons and three instances per combination. Samples, replicates, releases, configured layouts and selected external reader bookings vary under an independent seed stream. Single-method cases sample all three methods; multi-experiment cases include GFP alongside BCA and PicoGreen. Both objectives, three planners and three executions produce 1,080 outcomes. No case is removed after execution.

The certificate, longer-budget and SGS analyses reuse these designs and are retrospective extensions, not a new untouched test set. Certificate analysis escalates unresolved cases through 2-, 10- and 60-s caps; the single remaining case receives a separately recorded 300-s cap. Budget sensitivity uses a fixed 20-case subset, balanced at four cases per load, with every algorithm--budget combination executed afresh. Sources, configurations and retained failure records identify each extension. Source and configuration manifests distinguish initial freezes from later provenance annotations; local recording is not a public preregistration.

The checkers test explicit acceptance properties\cite{leucker2009}. The arithmetic scorer independently recomputes timing, resources and registered task identity from the supplied graph and catalog. The separate event-state pass recomputes component conservation, capacity, dead volume and material location from the event stream and initial containers. These are independent implementations that share specifications with the compiler and replay (Supplementary Table~\ref{tab:checker-inputs}). Schedule validation checks that rows implement the supplied task graph. It cannot establish that the graph contains every step of an independently specified method. A valid return passes every applicable check in this benchmark. Recipe conformity is unevaluated. Solver certificates apply to the configured constraints.

\subsection*{Modeled economics and capacity sensitivity}

Following the EPI construction of Woo and Keasling\cite{woo2024} and its application to modular biofoundry workflows\cite{heo2026}, we calculate $E_{\rm model}=\sqrt{(T/N)(C/N)}$, where $T$ is scheduled elapsed time in hours, $C$ is nominal consumable, machine and operator cost in CNY, and $N$ sums requested input samples or GFP positive-template groups, excluding technical replication and added controls. The same $N$ is used for time and cost within a workload. Units are $\sqrt{\mathrm{h\,CNY}}$ per requested input sample; this is not a dimensionless index. Since the methods yield different biological outputs and their mixture changes with load, absolute curves describe the constructed suite. Ratios compare identical workload compositions. All outcomes are retained; time, cost and EPI are computed only for valid returns. No biological success-rate adjustment is applied.

The registered stages provide explicit inputs, processes, outputs, durations and costs, corresponding to the information structure of robot-assisted modules (RAMs)\cite{heo2026}. They remain digital method stages rather than physically qualified modules. Neither the EPI calculation nor these stages supply capital cost, maintenance, observed biological success or realized financial benefit.

A separate retrospective sensitivity analysis recompiles all 60 designs under three catalogs: original resources, an additional KS4000-like shaker, or an additional iD5-like reader. Each added resource copies the original capability, capacity, duration and nominal rate, with an anchor displaced by 0.6 m in each configured layout. Existing bookings, consumables, single-operator capacity, waiting windows and deadlines remain fixed. Every run receives the same 2-s construction/search allowance and independent schedule, liquid and location checks. The 180 single executions retain all plans, failures, source hashes and modified configurations. This scalar-resource intervention excludes physical placement, temperature transitions, capital cost and payback.

The conditional water-recovery calculation sums the operation and transfer reservations and rounded-cent operator charges of the added staging branch in the representative plan. Expected avoided cost additionally requires natural error prevalence, the probability that late recovery fails, the cost of any repeat, and review overhead. These quantities were not observed; neither mutation counts nor a missing stock location substitutes for them.

\subsection*{Language tasks, models and inference expense}

The language test contains 72 supported requests derived from 24 semantic designs, each written in controlled English, open English and mixed Chinese--English, plus 12 requests with missing or contradictory information and 12 unsupported requests. Reference intents are defined before model execution and act as the benchmark oracle for intent comparisons, including the seven deadline mismatches. Deployment would require user confirmation of the typed intent or a separately evaluated intent-verification procedure. Correct compilation requires exact agreement on methods, counts, replicates, device identities, budget, deadline and releases, ignoring arbitrary experiment identifiers. Correct clarification requires a relevant field tag from the frozen alias list and a nonempty question. A post-study diagnostic identifies five relevant questions whose nested or free-text field tags fell outside that list, without replacing the primary scoring. Correct rejection requires a paired compiler-tool invocation and refusal with a reason relevant to the unsupported request; ordinary text, transport errors and unrelated budget failures do not count. The controlled rule parser uses its existing explicit budget, duration and assay grammar and may abstain; abstention is not scored as successful clarification or rejection.

Both models receive the same prompt, compiler tools and request set. Each request is executed once, with two additional executions for 12 prespecified requests per model, totaling 120 runs per model. The requested identifiers are \texttt{deepseek-flash} and \texttt{deepseek-v4-pro}; provider documentation maps these to DeepSeek-V4.1-Flash-1017 and DeepSeek-V4-Pro-0813\cite{deepseek}. The authoring loop sets a maximum output pool of 8,192 tokens and retains model/provider labels returned by the harness, tool calls, reasoning/output usage, errors and latency. Reported token-based fee estimates use the provider's dated prices, cache distinctions and peak/off-peak ranges, separately from modeled laboratory operating cost. The Supplementary Information reports a retrospective GLM probe using the official standard endpoint and zero-tariff GLM-4-Flash-250414, the identical frozen prompt and compiler tools, automatic tool choice and the same 8,192-token output limit. Its 96 test executions are scored separately from 12 development executions. Rate-limited GLM-4.7-Flash attempts and forced-tool diagnostic calls are retained but excluded from the comparison. Provider responses and token usage are recorded; a nominal zero tariff is not an invoice measurement.

\subsection*{Faults, location repair and controlled defects}

The 24 separately frozen repair workloads test the corrected carrier model under the fastest objective and independent arithmetic and state checks. For fault replanning, $t_{\mathrm{now}}$ denotes simulated outage onset on the parent plan's clock. Rows with start times at or before $t_{\mathrm{now}}$ are frozen at their original start, end and resource. A fixed transfer also retains its endpoints. All remaining operations and transfers satisfy $s_i\ge t_{\mathrm{now}}$. The modeled material snapshot is the parent ledger replay through that time. A returned replan is replayed from the same initial inventory and graph, with the fixed schedule prefix providing the historical operations and transfers. The solver takes schedule constraints and calendar blocks as inputs. It receives no independently measured stock or location snapshot. If the failed device has an active operation ($s_i\le t_{\mathrm{now}}<e_i$), the replan raises \texttt{IN\_FLIGHT\_FAILURE} and requires operator recovery. Reader faults block the interval $[1,3600)$\,s; overlapping unavailable intervals are treated as a union. The active-reader probe and the future-work replans are recorded in \path{source-data/v2/repair/faults.jsonl}.

The shaker study uses the 18 common-subset designs with a valid independent 60-s baseline and an eligible KS4000 incubation. The 240-s outage is injected 60\,s before that incubation. Replanning uses a 5-s construction-and-search cap, with independent checks of outage avoidance and preservation of started rows. Supplementary Table~\ref{tab:outage-proofs} indexes the original infeasibility returns and reports a separate retrospective timing reproduction. A separate exploratory 960-s outage produced 18 INFEASIBLE outcomes under the unchanged limits.

Asset-access testing exercises positive lifecycle traces and six invalid-order probes on each of 26 declared assets. The assay scheduler does not produce those traces. Mutation testing\cite{jiaharman2011} uses a fixed seed, 24 base plans and separate plan, asset and intent inputs. Supplementary Table~\ref{tab:mutation-fields} gives field-level changes and the construction criteria for the 407 records. The movement deletion removes paired custody events and retains the scheduled interval. Six same-station deletions preserve the station-level facts tested here. The separate 192-record challenge includes 162 construction-confirmed errors, including 48 edits to liquid-event doses relative to the unchanged compiled recipe. Of the other 30 records, three were station-equivalent deletions and 27 were unlabeled with respect to other constraints. A check flagged 25 of the 27 unlabeled records. These records are excluded from false-positive estimates. Raw mutations and diagnostics are retained.

\subsection*{Statistical reporting}

The workload design is the independent unit for schedule summaries. Repeated executions measure algorithmic/run variation and are averaged within each workload before uncertainty is computed. Percentile 95\% intervals use 10,000 workload-bootstrap resamples with a fixed seed. Paired relative makespan or cost changes are computed only for corresponding valid runs and then averaged within each jointly valid workload. The number of such workloads is reported alongside each effect; failed plans are never assigned a synthetic time or cost. The v4 EPI extension instead first averages valid repeated metrics within each workload, then computes paired percentage changes of those workload means; all three repeats must be valid for both methods. EPI intervals resample those paired workloads. Capacity sensitivity has one fresh execution per workload and scenario and is summarized descriptively, with mean within-workload percentage reductions and paired nominal cost differences. For language results, the main analysis uses the first execution of each request. Supported paraphrases are clustered by their 24 underlying semantic designs for pooled uncertainty, while the additional repeats are reported separately. Certificate, budget, fault and mutation extensions are reported as finite-suite counts. Mutation records share 24 underlying plans; the main mutation set also includes 72 probes on 24 sampled assets and seven observed intent errors. The exploratory set contains 168 plan variants and 24 access probes on 17 assets. These records are not independent replicates, and the separate 26-asset lifecycle study is not pooled with them. These intervals describe empirical resampling variability within the constructed suite; degenerate bands at 0 or 100\% do not imply zero uncertainty on new tasks. No significance tests, multiple-testing claims or biological sample sizes are inferred from them. We recorded the Python, NumPy, Matplotlib and solver versions used for the analyses.

\subsection*{Scope and limitations}

The scheduling benchmark was evaluated digitally. The workstation recordings demonstrate physical operation and readout but were not linked to benchmark plans by a shared run identifier. Layout dimensions, handling times and liquid-handling parameters are engineering assumptions that require physical qualification, as do collision-free motion and human inspection of the rendered scenes. The constructed mutations measure detection of specified errors, and separate asset-action tests cover declared device operations. Generalization beyond the three registered methods, the tested language models and the configured facility requires studies in additional laboratories. Self-building was examined only as a comparison of added modeled capacity; physical reconfiguration of the facility was not performed.

\subsection*{Data, code and research assistance}

The study records include the fixed requests, workload specifications, catalogs, model traces, scheduling outcomes and defect diagnostics. Supplementary Table~\ref{tab:evidence-versions} identifies the inputs and the separate timing, water-repair and digital-action checks. The code used for these analyses has not been released publicly. Native geometry and the original video are referenced through source manifests so that their licenses and versions remain explicit. Earlier LabscriptAI experimental data are not pooled into this study.

Language models assisted with code development, analysis scripts and English drafting and editing. The evaluated language-model runs are distinguished from this research assistance in the retained records. Figure renders use project geometry rather than image-generation models. The authors retain responsibility for the scientific content.

\section*{Funding}

\begingroup\raggedright
This work was financially supported by the National Key Research and Development Program of China (2021YFA0910800), the Strategic Priority Research Program of the Chinese Academy of Sciences (XDB0480000), Guangdong S\&T Program (2024B1111140001), National Natural Science Foundation of China (32488301), and Shenzhen Science and Technology Program (RCJC20221008092810021).\par\endgroup

\section*{Author contributions}

Yuan Gao conceived the study and wrote the manuscript. Tong Si supervised the study and provided resources.

\section*{Competing interests}

The authors declare no competing interests.

%% file: benchmark-table.tex
\begin{table}[!htbp]
\caption{Capability benchmark specification and observed results. The audience is biofoundry platform engineers and assay users preparing shared-device work. An experiment is one registered assay run; a workload is a set of experiments sharing resources and completion constraints. Acceptance properties and the initial test suites were fixed before their runs. No prospective performance thresholds or deployment stage gates were registered; the development decisions below are retrospective recommendations. An unmeasured practical alternative is listed explicitly rather than assigned an inferred score.}
\label{tab:benchmark}
\centering\footnotesize\setlength{\tabcolsep}{3pt}\renewcommand{\arraystretch}{1.15}
\begin{tabular}{p{.13\textwidth}p{.16\textwidth}p{.20\textwidth}p{.12\textwidth}p{.20\textwidth}p{.12\textwidth}}
\toprule
Capability / use case & Comparator & Acceptance property / performance target & Evaluation size & Observed result & Development decision \\
\midrule
Intent interpretation; convert a request & Controlled parser; two models & Exact method, samples and limits. Accuracy target not prespecified. & 72 supported, 12 clarify, 12 reject / model & Supported exact match: 24/72 rules; 66/72 Flash; 71/72 Pro. Deadline errors remain. & Continue; broaden models and external requests. \\
Concurrent scheduling; allocate devices and operator & Parallel greedy, serial FIFO, serial/parallel SGS & Every returned plan passes independent checks. Return-rate target not prespecified. & 60 designs; 1,080 initial outcomes; 20-design budget extension & 693/693 returned plans valid. Of 18 feasible subset designs: CP 18, SGS 12 and 4. Two further designs were proved infeasible. & Maintain checks; extend practical comparators. \\
Fault replanning; preserve started work & Original schedule within each outage scenario & Avoid outage; preserve started rows; retain deadlines/windows. & 24 reader; 18 shaker cases & Reader: 24 valid, no makespan increase. Shaker: 9 standard valid (+180 s), 9 tight proved infeasible (Table~\ref{tab:outage-proofs}). & Continue; qualify physical recovery. \\
Material state; locate required stocks & Timing and conservation checks; water-carrier omission & Required material at its operation station. Detection-rate target not prespecified. & 16 discovery plans; 24 repair workloads & Missing water movement localized; 24 repaired plans pass; 24 water-carrier omissions detected. & Recipe conformity unevaluated. Compare against a separately frozen method. \\
Asset access; validate action order & Positive and invalid access traces & Execute valid lifecycle; reject specified invalid order without state corruption. & 26 assets; 156 invalid-order probes & All positive traces accepted; all invalid-order probes rejected. Separate from assay execution. & Maintain contracts; integrate device adapters. \\
Practical deployment; compare alternatives & Manual scheduling; vendor analysis; real execution & Prospective criteria to be agreed with platform users. & Not yet observed & No manual, vendor-matched or new wet-lab comparison. & Collect external evidence before deployment claims. \\
\bottomrule
\end{tabular}
\end{table}

%% file: economics-results.tex
Concurrency improved the modeled time--cost index even when nominal costs tied. Applying the EPI construction\cite{woo2024} to the initial valid plans, CP-SAT reduced modeled EPI relative to parallel greedy by 2.54\% under the fastest objective (95\% workload-bootstrap interval 1.45--3.71\%; 32 jointly valid workloads). Cheapest-objective costs tied on all 34 jointly valid workloads; their EPI reduction was 2.24\% (1.23--3.37\%). Thus EPI summarizes the time--cost trade-off rather than providing independent evidence of expenditure reduction. Absolute per-sample curves are descriptive because assay composition changes with load (Supplementary Fig.~\ref{fig:economics}).

Under exclusive device use, the capacity sensitivity analysis identified an additional shaker station as a stronger intervention than a second reader. Single-batch capacity limits apply throughout; cross-assay co-incubation and batching are not modeled. Under the same nominal 2-s planning budget, the original configuration returned 52/60 valid plans, an additional hypothetical shaker returned 60/60, and an additional reader returned 53/60. The shaker supplied valid plans for all seven designs previously proved infeasible with the original resources. Among 52 jointly valid baseline--shaker workloads, mean within-workload percentage reductions in makespan and modeled EPI were 24.70\% and 13.72\%, while nominal cost increased by CNY~0.27 on average. Across the 52 valid first executions in the initial study, shaker occupancy had a median of 91.8\%, compared with 5.2\% for the reader (Fig.~\ref{fig:scheduling}d; Supplementary Fig.~\ref{fig:economics}). The capacity comparison isolates the effect of adding loading sites while holding operator capacity fixed.

Detected errors likewise cannot be assigned a realized saving without observing their consequences. In the representative workload, the explicit water-staging branch adds 34 operator seconds and CNY~0.58 at the nominal rate. Late manual recovery may therefore be inexpensive; loss of an entire GFP incubation is not implied by the location error alone. Conditional recovery and repetition scenarios, together with their unmeasured cost inputs, are supplied in the supplementary analysis.

%% file: supplementary.tex
\clearpage
\section*{Supplementary Information}
\setcounter{table}{0}
\renewcommand{\thetable}{S\arabic{table}}
\newcolumntype{L}[1]{>{\raggedright\arraybackslash}p{#1}}
\begin{table}[H]
\caption{Comparison with representative systems by reported scope. Coordination denotes assigned actions or handoffs across distinct devices. Shared-resource optimization denotes an explicit timing or allocation objective under resource constraints. Geometry denotes a reusable scene or instrument asset layer. Spatial state tracks the location or custody of material carriers. Simulation lists the properties simulated in the cited work. The final column distinguishes validation on a shared multi-assay workload from evaluation of individual protocols. NR indicates that the cited source does not report the particular capability.}
\label{tab:related-work}
\centering\footnotesize
\setlength{\tabcolsep}{3pt}
\renewcommand{\arraystretch}{1.16}
\begin{tabular}{L{.127\textwidth}L{.123\textwidth}L{.14\textwidth}L{.10\textwidth}L{.105\textwidth}L{.16\textwidth}L{.15\textwidth}}
\toprule
System & Multi-device coordination & Shared-resource optimization & Reusable geometry & Spatial material state & Simulation or digital replay & Validation scope \\
\midrule
LabBuilder~\cite{labbuilder} & NR & NR & Annotated 3D assets & Asset placement & Geometric, safety and navigation constraints & Generated layout benchmark \\
PRISM~\cite{prism} & Reported for qPCR & NR & NR & Deck layout and well assignments & Action and liquid-handling validation & Physical qPCR and simulated Cell Painting, evaluated separately \\
Roboliq~\cite{roboliq} & NR & Robot-program optimization & NR & NR & NR & Liquid-handling program generation and examples \\
LabCompiler~\cite{labcompiler} & Human--machine workflows & NR & NR & NR & Workflow verification & Human--machine workflows \\
McDannald et al.~\cite{nist} & Task-status dependencies and assignment & Scheduling with compatible shared batches & NR & NR & Scheduling scenarios & Resource utilization under workflow dependencies \\
VERID~\cite{verid} & Physical liquid handler, reader and transfer arm & NR & NR & Persistent entity tree and liquid state & State-aware simulation gate and recovery & Physical workflow with synchronized device state \\
AEGIS~\cite{aegis} & NR & NR & NR & Well and reagent rules & Source-level assay checks and runtime tip monitoring & OT-2 protocol benchmark and physical dye fault probes \\
MetaBioFab & Modeled station assignments and manual transfers & CP-SAT for shared devices and operator & 71 digital assets & Station-level carrier and well state & Timing, quantity and location checks on shared plans & Three assays benchmarked digitally. Analysis-island comparisons and Flex assays (Fig.~\ref{fig:physical-demo}). \\
\bottomrule
\end{tabular}

\smallskip
\parbox{.98\linewidth}{\footnotesize Evidence locations. LabBuilder, Secs.~3.1--3.3 and Table~3. PRISM, Secs.~2.4 and 3.2--3.3, including the qPCR workcell and simulated Cell Painting case. Roboliq, abstract and robot-program examples. LabCompiler, Secs.~3.3--3.4 and 5.4. McDannald et al., preprint Secs.~4--5. VERID, Secs.~2.1--2.4 and 6.1--6.2 (technical report, pp.~3--5 and 12--13). AEGIS, Secs.~1.1, 2.2 and 3.3. MetaBioFab, Figs.~\ref{fig:layers}--\ref{fig:scheduling} and Supplementary Tables~\ref{tab:checker-inputs} and~\ref{tab:event-trace}.}
\end{table}

\input{supplementary-p1.tex}

\setcounter{figure}{0}
\renewcommand{\thefigure}{S\arabic{figure}}
\begin{figure}[!htbp]\centering
\includegraphics[width=180mm]{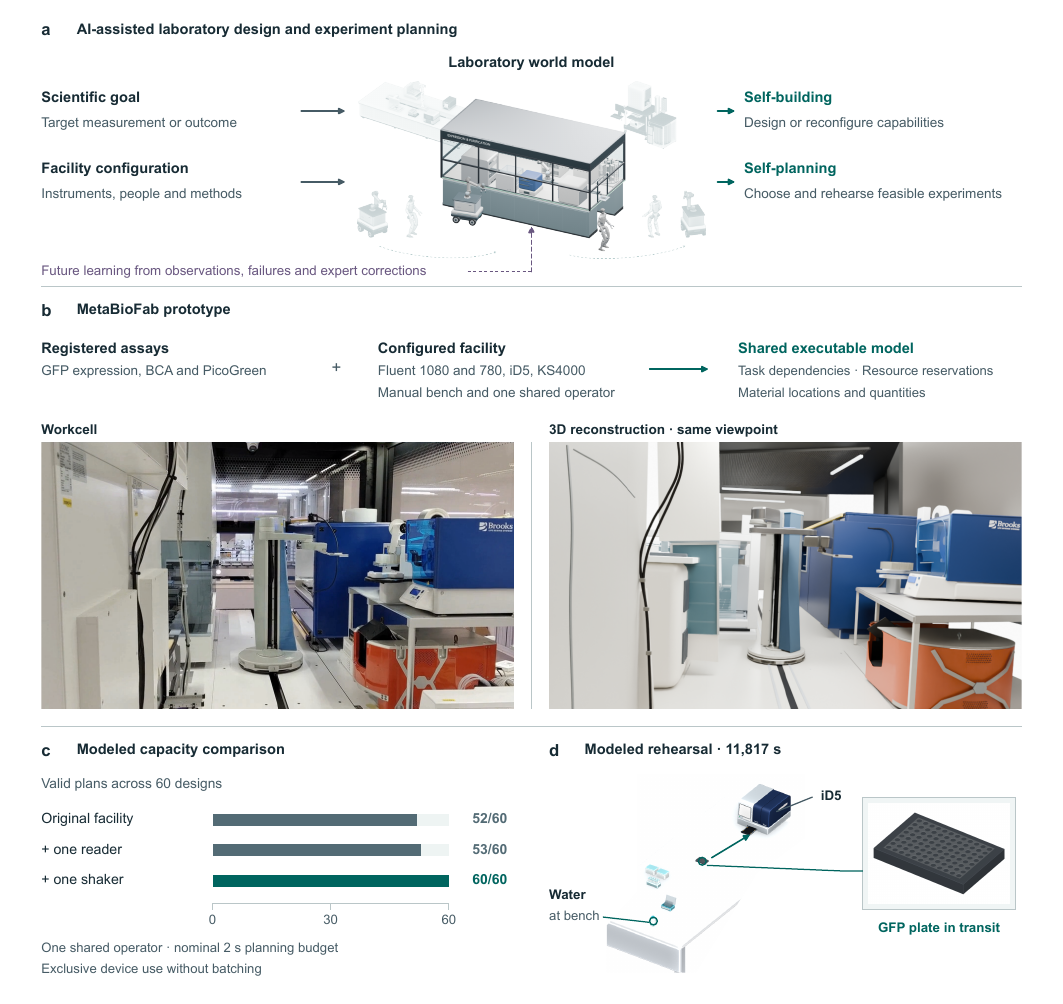}
\caption{\textbf{Laboratory world models and the MetaBioFab prototype.} \textbf{a,} A laboratory world model could reason from scientific goals to the capabilities a facility would need (self-building) and from a facility configuration to experiments it could support (self-planning). The dashed arrow shows how physical observations, failures and expert corrections could inform future model learning. \textbf{b,} MetaBioFab compiles reference intents for three registered assays against a configured facility and links task dependencies, resource reservations and material state. The photograph and reconstruction show the workcell from the same viewpoint. \textbf{c,} Across 60 designs with one shared operator and a nominal two-second planning budget, the original configuration returned 52 valid plans. Adding a modeled reader yielded 53, and adding a modeled shaker yielded 60. The comparison assumes exclusive device use without batching. \textbf{d,} At 11,817\,s in a representative plan, the GFP plate is in transit from the manual bench to the iD5 reader while dilution water remains at the bench.}
\label{fig:vision}
\end{figure}

\input{supplementary-v4-extra.tex}

\clearpage
\input{hardware-examples-v5}

\mainfig{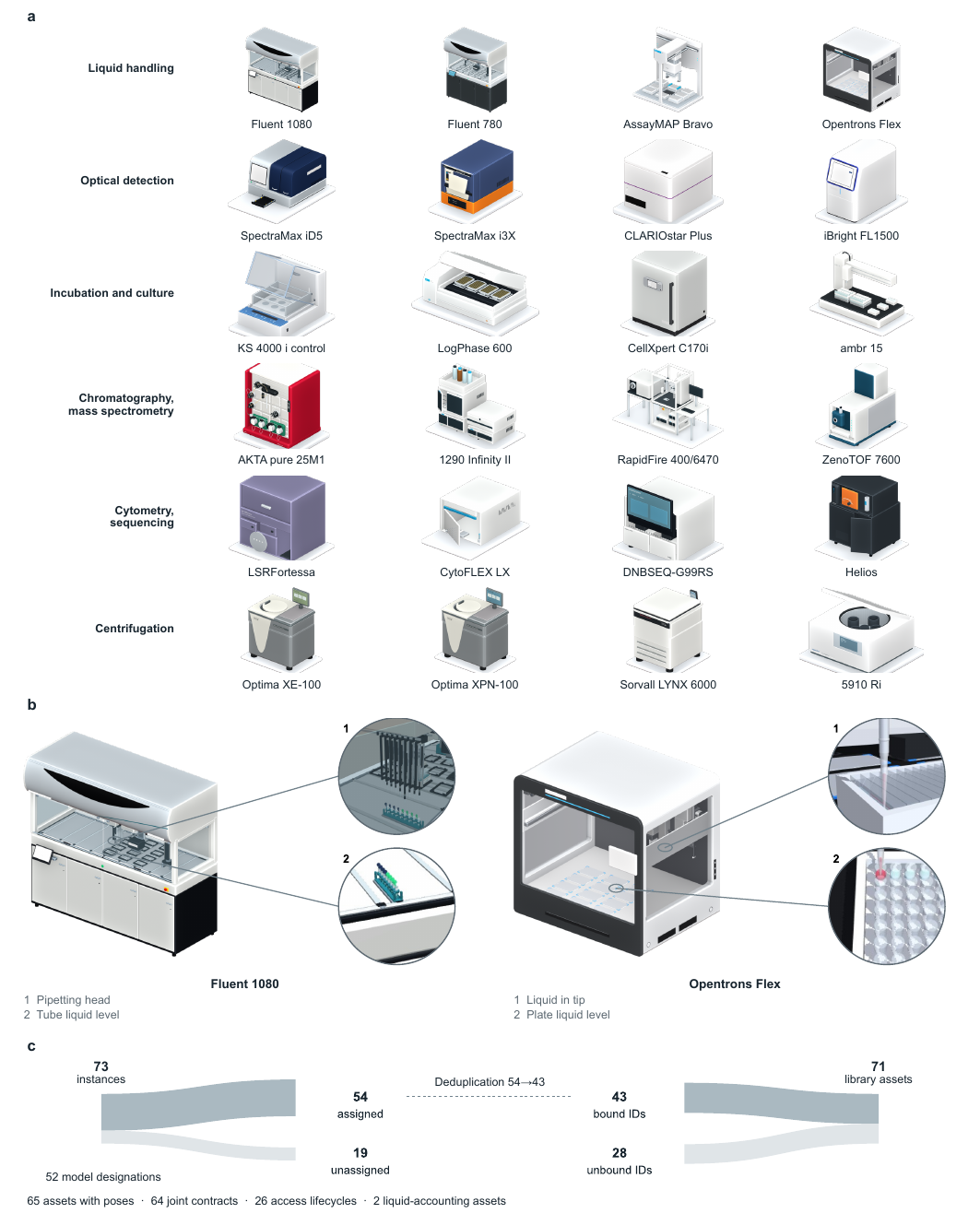}{\textbf{Facility bindings and executable asset features.} \textbf{a,} Twenty-four representative native assets, grouped by family and normalized within equal thumbnail cells; thumbnail sizes are not to scale. \textbf{b,} Complete Fluent~1080 and Opentrons Flex models with circular native-replay details. Fluent insets show a pipetting head and tube liquid level; Flex insets show liquid in a mounted tip and a 96-well plate. These depict a recorded GFP material-state example and a separate official-analysis-driven serial-dilution example, respectively. \textbf{c,} Inventory assignment and library binding counts. The connector between 54 instances and 43 asset identifiers denotes deduplication, so its width does not encode a conserved flow. The library contains 28 additional unbound identifiers. The feature counts overlap and refer to the frozen library contracts; the separate Flex protocol runtime is not counted as an additional library liquid profile.}{fig:assets}

%% file: supplementary-p1.tex
\subsection*{Scheduling outcomes and fault certificates}

\begin{table}[H]
\caption[Initial planning outcomes by planner and objective.]{Initial planning outcomes by planner and objective. Each row represents 60 workload designs and 180 executions (three per design). All valid executions returned a plan that passed the applicable schedule and state checks. The last column reuses the same executions, restricted to the 53 designs later certified feasible in the concurrent model (159 executions). FIFO proofs apply to the model with additional whole-experiment precedence. Source records are \path{source-data/v2/heldout/scheduling.jsonl} and \path{source-data/v3/scheduling/truth-final.json}. The separate 300-s follow-up resolved the remaining UNKNOWN design as infeasible.}
\label{tab:solver-status}
\centering\footnotesize
\setlength{\tabcolsep}{5pt}
\begin{tabular}{llrrrrrc}
\toprule
Planner & Objective & Valid & UNKNOWN & Other nonreturn & INFEASIBLE & Valid designs & Valid on 53 designs \\
\midrule
CP-SAT & Fastest & 156 & 6 & 0 & 18 & 52/60 & 156/159 \\
CP-SAT & Cheapest & 159 & 3 & 0 & 18 & 53/60 & 159/159 \\
Parallel greedy & Fastest & 96 & 0 & 84 & 0 & 32/60 & 96/159 \\
Parallel greedy & Cheapest & 102 & 0 & 78 & 0 & 34/60 & 102/159 \\
Serial FIFO & Fastest & 90 & 0 & 0 & 90 & 30/60 & 90/159 \\
Serial FIFO & Cheapest & 90 & 0 & 0 & 90 & 30/60 & 90/159 \\
\midrule
Total & & 693 & 9 & 162 & 216 & & \\
\bottomrule
\end{tabular}
\end{table}

All nine UNKNOWN outcomes are unresolved. The 162 heuristic nonreturns carry the code \texttt{NO\_GREEDY\_PLAN}. The 60-design denominator describes the full test, while the 53-design denominator conditions on retrospective feasibility certificates. The 180 and 159 denominators count executions. A valid design has at least one valid execution for that planner and objective.

\begin{table}[H]
\caption[The nine proved-infeasible 240-s KS4000 outage cases.]{The nine proved-infeasible 240-s KS4000 outage cases. The original records report termination status in \path{source-data/v3/scheduling/ks4000_outage.jsonl}. They did not retain solver elapsed time. The last column gives CP-SAT wall time from a retrospective reproduction with the same workload, outage and fixed rows, excluding model construction. The reproduction used OR-Tools 9.15.6755, one worker and seed~7. Its raw timing and fixed-row digests are in \path{source-data/v3/scheduling/ks4000-proof-timing.json}.}
\label{tab:outage-proofs}
\centering\footnotesize
\begin{tabular}{llrrlr}
\toprule
Workload & Policy & Outage start (s) & Outage end (s) & Original and reproduced status & Reproduced solver time (ms) \\
\midrule
heldout-006 & Tight & 680 & 920 & INFEASIBLE & 0.21 \\
heldout-009 & Tight & 1366 & 1606 & INFEASIBLE & 0.21 \\
heldout-018 & Tight & 500 & 740 & INFEASIBLE & 1.81 \\
heldout-021 & Tight & 500 & 740 & INFEASIBLE & 0.79 \\
heldout-030 & Tight & 320 & 560 & INFEASIBLE & 1.39 \\
heldout-033 & Tight & 478 & 718 & INFEASIBLE & 1.41 \\
heldout-042 & Tight & 478 & 718 & INFEASIBLE & 2.40 \\
heldout-045 & Tight & 320 & 560 & INFEASIBLE & 2.38 \\
heldout-054 & Tight & 298 & 538 & INFEASIBLE & 3.17 \\
\bottomrule
\end{tabular}
\end{table}

\subsection*{Versioned event and material-state contract}

The frozen repair records pair \texttt{biofoundry.taskgraph.v3} with \texttt{biofoundry.schedule.v2}. The task graph binds task IDs to capability, candidate resources, \texttt{carrier\_ids} and per-dependency \texttt{dependency\_carriers}. An operation row binds the task to a resource and time interval. A transfer row links two task IDs, with explicit source and destination stations and an operator reservation. Event records give \texttt{time\_s}, \texttt{phase}, \texttt{task\_id}, \texttt{kind}, \texttt{resource}, \texttt{container\_ids} and, for liquid completion, source--destination--volume triples. Initial containers define component volumes, capacity, dead volume and parent identifiers. In these plans a well has one plate parent and inherits its station through that parent. The independent scorer follows the parent chain to the root.

At operation start, listed carriers must be at the resource or its staging location, with the declared preparation-stock exception for \texttt{manual\_inputs}. Operation start places those carriers at the resource. Transfer start checks the source station and marks each root \texttt{transit:<task-id>:<carrier-id>}. The root remains unavailable for stationary use until transfer finish stages it at the destination. Operation finish stages carriers at that resource. Liquid completion checks source and destination custody at the task station before applying proportional component withdrawal and addition. Exclusive station and operator reservations constrain overlapping operations and transfers. These checks cover declared resource intervals and station custody. The model provides no independent geometric collision or general carrier-locking guarantee.

The event generator orders events by timestamp. For events with the same timestamp, it places finishes first and uses task ID to break remaining ties. Starts and liquid completions share the same priority. Equal keys preserve generation order, so a start precedes a same-task liquid completion if they tie. For zero-cleanup tasks such as plate preparation, a tied finish stages the carrier before its liquid completion, and staging counts as custody at that station. A tied outgoing transfer starts after that completion because the operation ID is a prefix of its transfer ID. The cross-language audit compares replay of the same ordered event stream. A replay at $t$ includes every event with timestamp $\le t$ and shows the post-event state at that boundary. Device activity uses half-open intervals $[s_i,e_i)$. The independent state scorer uses a $10^{-8}\,\mu$L slack for dead-volume and capacity comparisons and flags component-total discrepancies greater than $10^{-7}\,\mu$L. The production ledger checks per-container and global component sums with a $10^{-7}\,\mu$L tolerance. The separate Python--JavaScript replay audit sampled every distinct boundary and the midpoint between adjacent boundaries, including time zero and the makespan. In 2,334 states across 24 repair plans, the maximum component or total-volume difference was zero, as were the identity, location and device-action mismatch counts.

An independent scorer checked the event and ledger outputs. A separate browser implementation provided a cross-language check, recorded in \path{source-data/v2/browser-summary.json}.

\begin{table}[H]
\caption[Water-stock diagnosis and repair trace.]{Water-stock diagnosis and repair trace. The discovery diagnostic is for \texttt{test-00}, obtained by replaying the archived taskgraph v2 plan. The illustrated repair is \path{source-data/v2/repair/plans/repair-000.json}. The post-assembly deletion diagnostic is in \path{source-data/v2/repair/injections.jsonl}. The discovery and repair IDs refer to different workloads.}
\label{tab:event-trace}
\centering\footnotesize
\begin{tabular}{p{.15\textwidth}p{.31\textwidth}p{.44\textwidth}}
\toprule
Case & Event or audit point & Observed or required water-stock state \\
\midrule
\texttt{test-00} & Immediately before the \texttt{J1:prepare\_plate} liquid event & At Fluent~1080 staging (\texttt{device:19}). Liquid use requires \texttt{bench}. \\
\texttt{repair-000} & 874--901\,s, 5-m transfer to water staging & \texttt{E1:WATER} leaves Fluent~1080, is marked in transit, then is staged at the bench. \\
\texttt{repair-000} & 901--911\,s, staging task and bench handoff & The stock remains on the bench station and is staged for plate preparation. \\
\texttt{repair-000} & 11,773\,s start, 11,857\,s liquid completion & Bench custody at start. The stock supplies 80\,$\mu$L to each GFP read well at liquid completion. \\
Water omitted & 11,857\,s, liquid completion & The independent diagnostic records Fluent~1080 staging instead of the required bench location. \\
\bottomrule
\end{tabular}
\end{table}

\begin{table}[!htbp]
\caption[Observed planner-call times]{Observed planner-call times under the nominal two-second planning allowance. The initial rows pool both objectives. The 20-design rows use the fastest objective. Times cover the planner call, including returned-plan assembly and any internal validation. They exclude independent scoring. The final column counts calls more than 1\,ms over the nominal allowance. Source fields are \texttt{planning\_s} in \path{source-data/v2/heldout/scheduling.jsonl} and \texttt{wall\_s} in \path{source-data/v3/scheduling/cp_sat_budget_curve.jsonl} and \path{source-data/v3/scheduling/sgs_v33_runs.jsonl}.}
\label{tab:planner-wall-times}
\centering\footnotesize
\begin{tabular}{lrrrr}
\toprule
Planner & Calls & Median (s) & Maximum (s) & Calls $>2.001$\,s \\
\midrule
Initial CP-SAT & 360 & 0.073 & 3.691 & 45 \\
Initial parallel greedy & 360 & 2.000 & 2.232 & 38 \\
Initial serial FIFO & 360 & 0.042 & 1.508 & 0 \\
20-design CP-SAT & 20 & 0.084 & 2.083 & 4 \\
20-design serial SGS & 20 & 0.033 & 2.000 & 0 \\
20-design parallel SGS & 20 & 0.022 & 1.326 & 0 \\
\bottomrule
\end{tabular}
\end{table}

The transfer-event deletion test removes two custody events and retains their transfer row. The 72 records sample 11 dependency types, including preparation-to-assembly (20), assembly-to-incubation (11) and nine other types. Edge IDs for all 72 are in \path{source-data/v3/mutations/mutants.jsonl}. In the water-carrier omission test, by contrast, the mutated carrier lists omit water after assembly while the liquid-transfer triples still name it. A liquid-use check can detect the latter discrepancy, whereas detecting a reagent missing from both declarations would require an independent specification.

\subsection*{Checker inputs and construction truth}

\begin{table}[H]
\caption{Checker inputs, reference rules and shared dependencies. Independent implementations can still inherit a specification omission.}
\label{tab:checker-inputs}
\centering\footnotesize
\setlength{\tabcolsep}{4pt}
\begin{tabular}{p{.13\textwidth}p{.24\textwidth}p{.27\textwidth}p{.28\textwidth}}
\toprule
Check & Input & Reference rule or oracle & Shared dependencies and scope \\
\midrule
Intent & Typed intent and raw benchmark request & Author-written reference intent frozen before inference & Shared intent field schema. Compares methods and limits at intent level. \\
Schedule & Rows, reservations, task graph, catalog, bookings & Independent arithmetic for registered rows, durations, eligibility, precedence, resource conflicts, deadlines and costs & Uses the supplied compiler graph and catalog. Graph completeness against an external method is unevaluated. \\
Quantity & Initial container ledger and ordered liquid events & Independent component bookkeeping, capacity and dead-volume checks & Uses the same initial inventories and event semantics. Recipe doses and roles are unevaluated. \\
Location & Initial parent hierarchy and ordered custody and liquid events & Independent station checks at operation and transfer starts and at liquid completion & Uses the same carrier declarations and event stream. Missing declarations shared by graph and event generation can escape checks. \\
Asset access & Separate declared lifecycle and action sequence & Expected acceptance or rejection of specified valid or invalid action orders & Uses declared contract and initial state. Evidence is separate from the assay schedule. \\
Recipe conformity & Per-well doses, composition and control roles would be required & Would require a separately frozen method specification & Unevaluated by the above checkers. \\
\bottomrule
\end{tabular}
\end{table}

\begin{table}[H]
\caption[Field-level mutation examples and construction criteria.]{Field-level mutation examples and construction criteria. IDs index \path{source-data/v3/mutations/mutants.jsonl}. The moderate-volume example indexes \path{source-data/v3/mutation-challenge-annotated.jsonl}. The construction criterion is defined from the inputs before checking the recorded detector result.}
\label{tab:mutation-fields}
\centering\footnotesize
\setlength{\tabcolsep}{4pt}
\begin{tabular}{L{.17\textwidth}p{.39\textwidth}p{.35\textwidth}}
\toprule
Record & Before to after & Construction criterion \\
\midrule
Movement, \texttt{v3-0040} & Delete start and finish events on the assembly-to-water-staging edge. Keep the schedule interval, task graph and liquid actions. & A required carrier no longer reaches its later station. Timing sees unchanged rows (0/72). Location flags all 66 cross-station removals. In this example, water staging fails its custody check at 848 s. Six same-station removals are equivalent for tested station custody, interval and component properties. \\
Device, \texttt{v3-0112} & Set assembly row \texttt{resource} from \texttt{device:18} to \texttt{bench}. Keep the compiled task and intent. & New resource fails the frozen task's device eligibility. \\
Time, \texttt{v3-0184} & Shift incubation start from 560 to 532\,s. Shift end, process times and associated reservations. & The new start precedes the dependency's completion. \\
Extreme volume, \texttt{v3-0256} & Change one event's transfer amount from 5 to 100,005\,$\mu$L. Retain source and destination IDs, initial stocks and compiled dose. & Requested delivery exceeds available stock or receiving capacity. Only the event amount is edited. The original encoded recipe stays fixed. \\
Access, \texttt{v3-0328} & Append a second load after closing the access state in the cytometer contract trace. & The closed access state forbids loading under the declared contract. Expected code is \texttt{ACCESS\_CLOSED}. \\
Deadline, \texttt{v3-0400} & Recorded typed deadline 25,200\,s versus the reference deadline 21,600\,s. & The prewritten reference encodes the requested deadline. \\
Moderate volume, \texttt{v3-challenge-0000} & Change one event's dose from 25 to 20\,$\mu$L. Keep the source and destination IDs, initial stocks, schedule and original compiled dose. & The delivered dose differs from the original encoded recipe. A balanced source debit and destination credit can preserve totals. This construction reference does not establish external method validity. \\
\bottomrule
\end{tabular}
\end{table}

\begin{table}[!htbp]
\caption[Outcome states on the 20-design subset]{Outcome states on the 20-design scheduling subset by configured planning budget. CP-SAT proved \texttt{heldout-051} and \texttt{heldout-057} infeasible at each budget. Valid returns from all three planners lie among the remaining 18 designs. The sources are \path{source-data/v3/scheduling/cp_sat_budget_curve.jsonl} and \path{source-data/v3/scheduling/sgs_v33_runs.jsonl}.}
\label{tab:subset-status}
\centering\footnotesize
\begin{tabular}{lrrrrr}
\toprule
Planner & Budget (s) & Valid & INFEASIBLE & Unresolved & Heuristic nonreturn \\
\midrule
CP-SAT & 2 & 18 & 2 & 0 & 0 \\
CP-SAT & 10 & 18 & 2 & 0 & 0 \\
CP-SAT & 60 & 18 & 2 & 0 & 0 \\
Serial SGS & 2 & 12 & 0 & 1 & 7 \\
Serial SGS & 10 & 12 & 0 & 0 & 8 \\
Serial SGS & 60 & 12 & 0 & 0 & 8 \\
Parallel SGS & 2 & 4 & 0 & 0 & 16 \\
Parallel SGS & 10 & 4 & 0 & 0 & 16 \\
Parallel SGS & 60 & 4 & 0 & 0 & 16 \\
\bottomrule
\end{tabular}
\end{table}

\begin{table}[!htbp]
\caption{Versions and evidence locations. The 60-design benchmark, repair workloads and device-choice examples use the frozen taskgraph-v3 compiler. Mutation tests use saved plans from the repair set.}
\label{tab:evidence-versions}
\centering\footnotesize
\begin{tabular}{L{.29\textwidth}L{.63\textwidth}}
\toprule
Evidence & Source and scope \\
\midrule
Discovery & Archived held-out plans generated by the taskgraph v2 compiler, before the water-staging correction. \\
Initial scheduling and repair & \path{source-data/v2/}. Taskgraph v3, schedule v2. Includes the original 60-design benchmark, the separately frozen 24-workload repair set, and reader replans. \\
Scheduling extensions and mutations & \path{source-data/v3/}. Certificates, common-subset runs, shaker outages, the frozen v3.1 mutation suite and the separate exploratory challenge. \\
Economics and device choice & \path{source-data/v4/} and \path{source-data/v5/hardware-examples/}. Modeled economics, capacity scenarios and 18 illustrative profile interventions. \\
Retrospective rechecks & \path{source-data/v3/scheduling/ks4000-proof-timing.json} and \path{source-data/v3/opus-review-rechecks.json}. Shaker proof timings, legacy GFP reruns and digital action guard outcomes. \\
\bottomrule
\end{tabular}

\smallskip
\parbox{.93\linewidth}{\raggedright\footnotesize
Revised compiler used for the benchmark (taskgraph v3). Recorded checksum of the methods module:\\
SHA-256: \path{69f29b5d6c8a4d1d149a7ced09dd41f9c4f8cde7de8c5230fd0a2d008c95e2ee}.\\
The discovery runs used the earlier taskgraph v2 compiler.}
\end{table}

%% file: supplementary-v4-extra.tex
\subsection*{Language evaluation and routing diagnostics}
The rule parser compiled all 24 controlled requests and abstained on all 48 open/mixed supported requests. It also abstained on 9/12 clarification requests and all 12 unsupported requests; the other three clarification requests were incorrectly compiled. Abstention does not constitute successful clarification or rejection. Flash and Pro scored 8/12 and 11/12 under the fixed clarification field aliases. A separate reading of the five remaining questions found relevant requests for missing information, expressed through nested or free-text fields outside those aliases; primary strict scores remain unchanged. Prespecified repeat executions succeeded on 22/24 Flash and 24/24 Pro runs.

A retrospective GLM-4-Flash-250414 probe used the same system prompt, user requests, two tools, automatic tool choice and 8,192-token output cap at the official standard endpoint. All 96 test calls returned successfully at the API level without proposing any tool calls, yielding 0/96 strict successes; the 12 development calls are separate. A direct endpoint diagnostic reproduced the no-tool behavior with the user message present. Forced-tool diagnostics and rate-limited GLM-4.7-Flash attempts are retained as development records. These observations identify a negative routing configuration, not a general cross-provider performance ranking. They do not replace a matched comparison with additional mainstream models.

\begin{figure}[H]\centering\includegraphics[width=180mm]{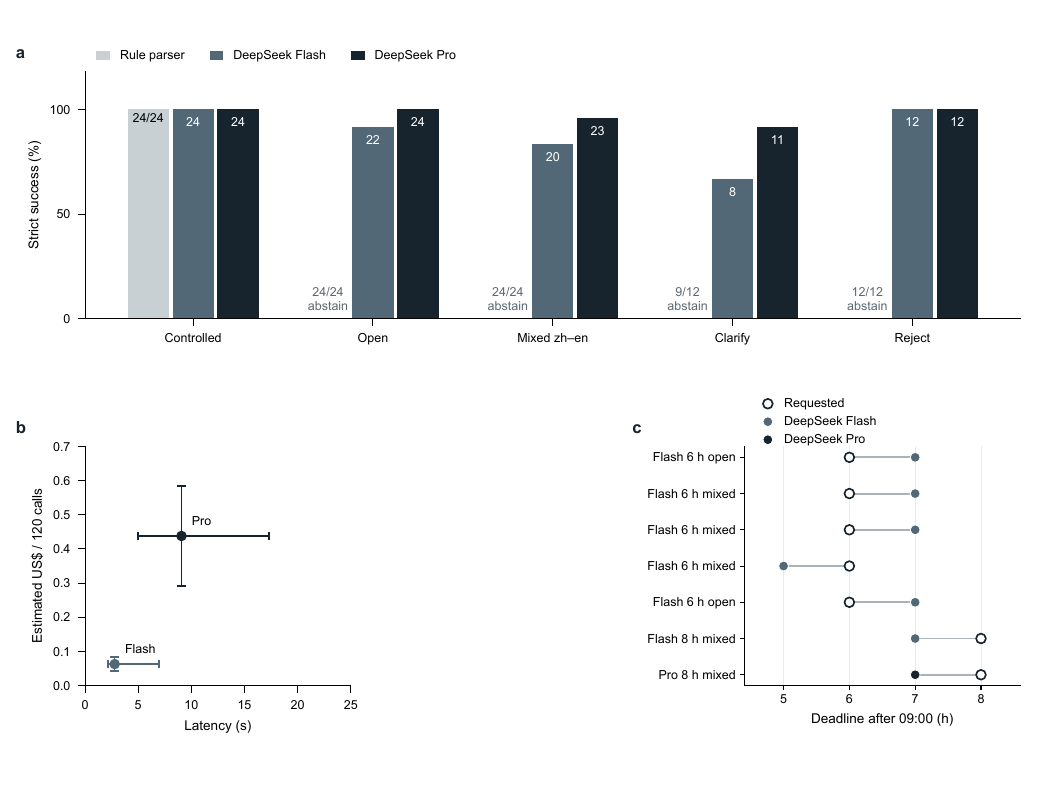}\caption{\textbf{Language interpretation and observed deadline errors.} \textbf{a,} Strict first-run success, with 24 supported requests per style and 12 clarification or rejection requests. Numbers inside model bars are successful counts. Parser abstentions are shown separately; three clarification requests were instead incorrectly compiled. \textbf{b,} Median first-run latency versus tariff-estimated aggregate fee for 120 calls. Horizontal ranges are empirical fifth--95th latency percentiles; vertical ranges reflect provider-price/cache assumptions, not confidence intervals or invoices. \textbf{c,} The seven observed supported-request mismatches, comparing requested and returned completion horizons. Full assay identities and verbatim requests are retained in source data.}\label{fig:language}\end{figure}

\begin{figure}[H]\centering\includegraphics[width=180mm]{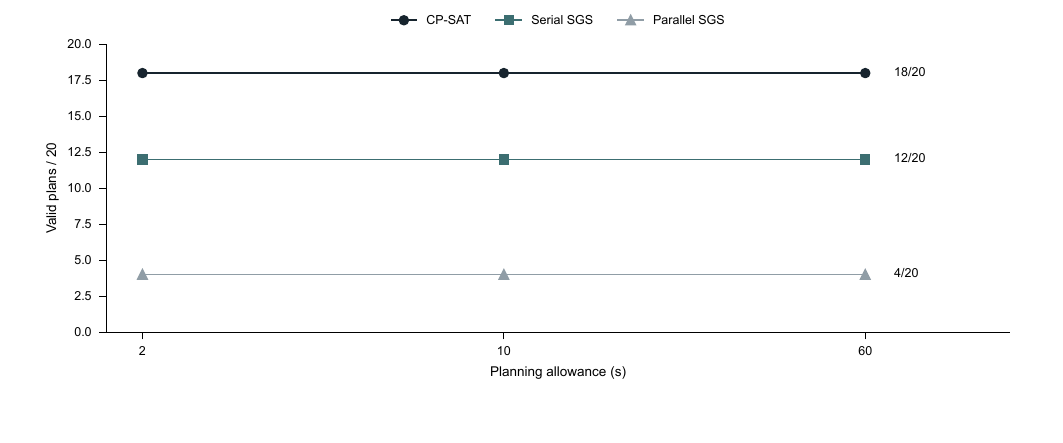}\caption{\textbf{Matched planning allowances.} Each point uses 20 independently rerun workload designs at a 2-, 10- or 60-s construction/search allowance. The plotted denominator is all 20 designs. Table~\ref{tab:subset-status} identifies the 18 feasible designs for interpreting the conditional return counts. The heuristics use their fixed development-selected policy and do not restart after terminal failure; one serial-SGS 2-s run reached its allowance.}\label{fig:budget}\end{figure}

\subsection*{Economic interpretation and conditional error consequences}
The modeled EPI uses scheduled elapsed time and nominal costs, not measured operation time, invoices or biological success. For the fastest objective, the paired CP-SAT--FIFO reduction is 5.27\% (95\% workload-bootstrap interval 3.59--6.99\%; 30 jointly valid designs); the cheapest-objective reduction is 5.87\% (4.01--7.77\%; 30 designs). The main comparison with parallel greedy uses 32 and 34 jointly valid designs, respectively. No failed outcome receives an imputed time, cost or EPI.

In the capacity sensitivity analysis, an additional reader yielded a mean within-workload makespan reduction of 0.33\% and an EPI reduction of 0.14\% across 52 jointly valid designs, while mean nominal cost increased by CNY~0.51. The mean absolute makespan change was an increase of 2.67\,s and the median relative change was zero, reflecting heterogeneous effects. Some finite-budget incumbents became slower even though the expanded resource set retained all original choices. These are search outcomes, not proofs that additional hardware worsens the optimal schedule. Adding a reader produced a valid plan for one additional design. Adding a shaker produced valid plans for all eight designs that lacked a valid baseline plan. Seven of these eight baseline designs were eventually proved infeasible with the original resources, while the remaining design was a finite-budget search failure.

In the compact demonstration workload (\path{source-data/v2/example.json}), the 3-m Fluent~1080-to-bench transfer takes 24\,s, followed by 5\,s for staging and 5\,s for the local handoff. At CNY~60 per hour, rounding each reservation charge up to the next cent gives CNY~0.40, 0.09 and 0.09 (CNY~0.58 total). The 5-m route in repair-000 instead takes 27\,s (Supplementary Table~\ref{tab:event-trace}). If the omission is noticed during setup and recovered manually, neither reagent loss nor repetition necessarily follows. If a later condition makes samples unusable, the cost of repeating the affected assay would need to be measured. An expected avoided-cost model requires the natural error frequency, probability of unsuccessful recovery and repeat costs, less rehearsal and review overhead. These inputs remain unobserved. Directed or randomized mutation frequencies cannot estimate them, and a three-hour GFP incubation is not automatically wasted by missing dilution water.

\begin{figure}[H]\centering\includegraphics[width=180mm]{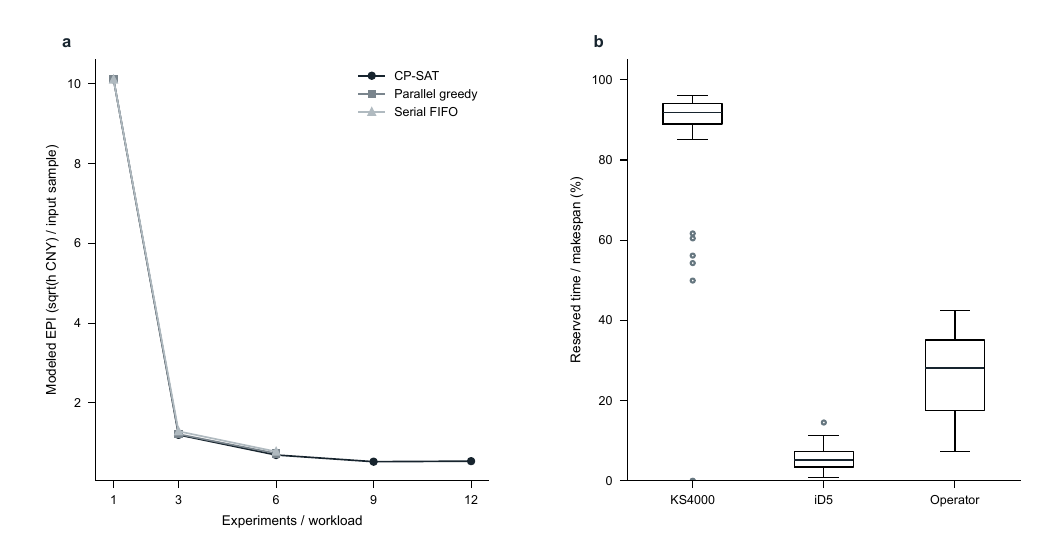}\caption{\textbf{Descriptive modeled EPI and resource occupancy.} \textbf{a,} Mean EPI across valid workload means under the fastest objective. Different loads contain different assay mixtures and sample counts; these curves are not matched biological productivity comparisons. Missing points indicate no valid plan. \textbf{b,} Reserved time divided by makespan for the 52 valid first CP-SAT executions in the initial study. Boxes show the median and interquartile range; whiskers extend to 1.5 times the interquartile range and points show remaining observations. Occupancy is a model output, not measured facility utilization.}\label{fig:economics}\end{figure}

\begin{figure}[H]\centering\includegraphics[width=180mm]{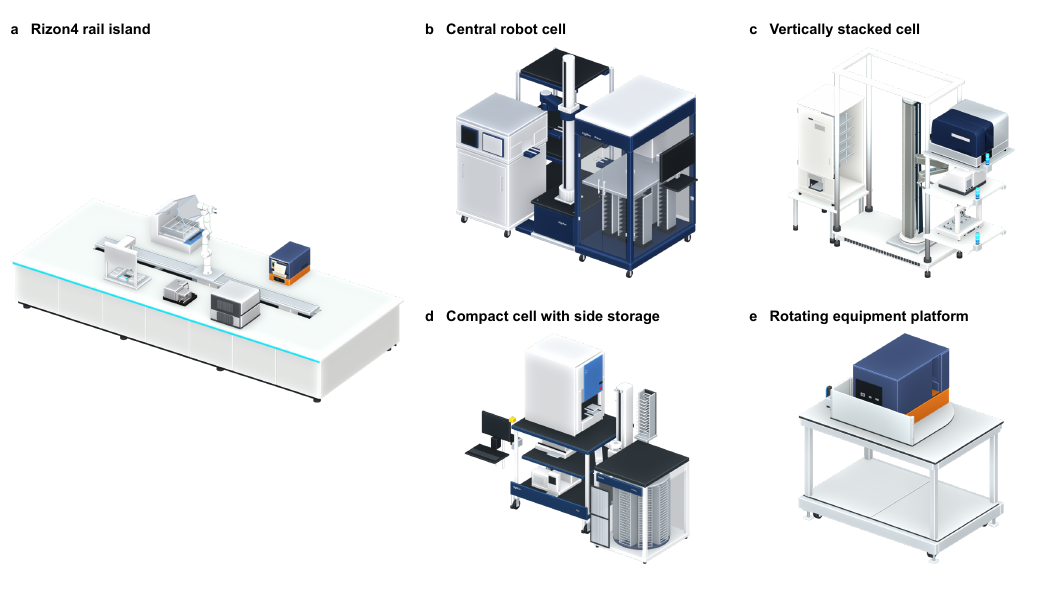}\caption{\textbf{Five digital layouts for biofoundry workcells.} \textbf{a,} A rail-mounted Rizon4 arm serves stations arranged along a bench. \textbf{b,} Instruments surround a central robot. \textbf{c,} A multilevel rack places instruments at different heights. \textbf{d,} A compact stacked cell includes a side storage unit. \textbf{e,} A compact rotating platform carries one SpectraMax i3X plate reader. Views are scaled individually. These reference layouts were outside the five-station scheduling benchmark.}\label{fig:rizon}\end{figure}

%% file: hardware-examples-v5.tex
\section*{Additional device-binding examples}
\begin{table}[htbp]\centering\small
\caption{Illustrative availability and objective interventions on registered liquid-handler profiles. Each row is one planning call under a nominal two-second budget with an independently checked returned plan. All rows pass arithmetic, mass and material-location checks. Time and cost are modeled, with the same input samples and method settings as the single-assay extracts of the recorded example; these are explanatory cases rather than a new unseen benchmark.}\label{tab:hardware-examples}
\begin{tabular}{llllrr}\toprule Assay & Available handlers & Objective & Selected & Time (s) & Cost (CNY)\\\midrule
BCA & 1080 + 780 & fastest & 1080 & 3965 & 196.30\\
BCA & 1080 + 780 & cheapest & 780 & 4430 & 192.01\\
BCA & 1080 & fastest & 1080 & 3965 & 196.30\\
BCA & 1080 & cheapest & 1080 & 3965 & 196.30\\
BCA & 780 & fastest & 780 & 4430 & 192.01\\
BCA & 780 & cheapest & 780 & 4430 & 192.01\\
PicoGreen & 1080 + 780 & fastest & 1080 & 1284 & 196.08\\
PicoGreen & 1080 + 780 & cheapest & 780 & 1603 & 192.93\\
PicoGreen & 1080 & fastest & 1080 & 1284 & 196.08\\
PicoGreen & 1080 & cheapest & 1080 & 1284 & 196.08\\
PicoGreen & 780 & fastest & 780 & 1603 & 192.93\\
PicoGreen & 780 & cheapest & 780 & 1603 & 192.93\\
GFP & 1080 + 780 & fastest & 1080 & 11770 & 141.17\\
GFP & 1080 + 780 & cheapest & 780 & 11810 & 139.68\\
GFP & 1080 & fastest & 1080 & 11770 & 141.17\\
GFP & 1080 & cheapest & 1080 & 11770 & 141.17\\
GFP & 780 & fastest & 780 & 11810 & 139.68\\
GFP & 780 & cheapest & 780 & 11810 & 139.68\\
\bottomrule\end{tabular}\end{table}